\documentclass[titlepage]{resource/style/antgrouplmr}
\setcitestyle{numbers,super}
\usepackage{xspace}
\usepackage{listings}

\newcommand{\methodname}{LYNIC\xspace}
\usepackage{tabularx}
\usepackage{longtable}

\newcounter{extendeddata}

\newcolumntype{M}{>{\raggedright\arraybackslash}p{32mm}}
\newcolumntype{E}{>{\centering\arraybackslash}X}

\newcommand{\edheading}[2]{%
  \refstepcounter{extendeddata}\label{#1}%
  {\centering\textbf{Extended Data Table \theextendeddata. #2}\par}\smallskip
}
\newcommand{\edcontinued}[1]{%
  {\centering\textbf{Extended Data Table \theextendeddata\ (continued). #1}\par}\smallskip
}
\newenvironment{edpanel}[1][1]{%
  \par\addvspace{.45\baselineskip plus .5\baselineskip}\noindent
  \begin{minipage}{\linewidth}\footnotesize
  \setlength{\tabcolsep}{3pt}\setlength{\parskip}{0pt}%
  \renewcommand{\arraystretch}{#1}%
}{%
  \end{minipage}\par
}
\newcommand{\edscore}[2]{\ensuremath{#1\, {\scriptstyle\pm #2}}}

\newcommand{\edmissing}{\textemdash}
\newcommand{\edcompact}{%
  \fontsize{7.3pt}{9pt}\selectfont\setlength{\tabcolsep}{1.5pt}\renewcommand{\arraystretch}{1.2}%
}

\usepackage{newfloat}
\DeclareFloatingEnvironment[name={Extended Data Figure}]{edfigure}

\title{Learning the dynamics of clinical trajectories during hospitalization}
\shorttitle{\methodname: Learning the dynamics of clinical trajectories during hospitalization}

\brandname{AntHealth}
\teamauthor{The \methodname Project Team}
\date{}

\makeatletter
\renewcommand{\ant@teamnote}{\stepcounter{footnote}\xdef\ant@teamnotenumber{\thefootnote}\hyperlink{authorsnote}{\textsuperscript{\ant@teamnotenumber}}}
\fancypagestyle{antfirst}{\fancyhead[C]{}\fancyhead[L]{\ant@brandmark}\fancyhead[R]{\normalfont\fontsize{8}{10}\selectfont\itshape\ant@isodate\@date}\fancyfoot[L]{\parbox[b]{\textwidth}{\fontsize{8}{10}\selectfont\noindent\hypertarget{authorsnote}{\llap{\textsuperscript{\ant@teamnotenumber}}}Authors are listed in the \hyperref[sec:contributions]{Contributions} section.\\\textcopyright\, \the\year{} \ant@brand. All rights reserved.}}\fancyfoot[R]{}}
\makeatother

\abstract{
Modern healthcare generates vast amounts of heterogeneous clinical data, yet integrating these data into unified patient representations that generalize across clinical tasks remains a fundamental challenge. During hospitalization, this challenge is compounded by the high temporal density and irregular timing of diverse clinical observations and therapeutic interventions. Here we present LYNIC, a medical world model that learns the dynamics of inpatient clinical trajectories. We assembled a corpus of 506.4 million clinical events, and pretrained LYNIC on 2.09 million stays from 1.49 million patients. LYNIC learns a unified representation space encompassing over 53,000 standardized clinical concepts spanning diagnoses, medications, laboratory tests, examinations and procedures, alongside free-text clinical narratives. Through self-supervised learning, LYNIC predicts the timing of the next clinical event and its representation in this shared space. At inference, LYNIC combines observed and predicted event embeddings to form a unified patient representation.
To assess the generalizability of these patient representations, we evaluated LYNIC on 606 prediction and retrieval tasks across 10 clinical task families involving 37,074 patients from two hospital cohorts. Frozen LYNIC representations supported a broad range of clinical applications, spanning patient phenotyping, clinical risk assessment and outcome prediction during and after hospitalization.
Beyond clinical prediction, we demonstrate the potential of LYNIC as a clinical search engine for identifying patients with similar clinical trajectories and retrieving candidate cohorts based on free-text eligibility criteria.
By learning transferable patient representations from longitudinal clinical records, LYNIC provides a foundation for advancing clinical prediction and data-driven medical research.
}

\begin{document}
\maketitle
\raggedbottom
\setlength{\emergencystretch}{1em}

\section{Introduction}
\label{sec:introduction}

Inpatient care requires looking beyond a patient's current condition to predict how their health states will evolve over the coming hours and days. Key clinical decisions, such as detecting organ failure early, estimating recovery time and planning safe discharge, depend on anticipating a patient's future clinical course rather than only summarizing current findings. However, a patient's underlying physiological state cannot be observed directly. Instead, it is recorded over time through clinical notes, laboratory results, imaging reports, medication orders and surgical procedures that arrive at irregular intervals. Even patients admitted with the same initial diagnosis often follow very different trajectories depending on their physiological reserve and response to treatment.

Many clinical artificial intelligence (AI) models summarize observed text or structured records separately for downstream prediction. Pretrained clinical text encoders such as PubMedBERT\citep{gu2022pubmedbert} and GatorTron\citep{yang2022gatortron}, as well as long-context clinical and general embedding models such as BCModernBERT\citep{sounack2025modernbert} and OpenAI embedding 3\citep{openai2024embedding}, compress concatenated notes into a single static vector. Concatenating notes across days can obscure the timing of events and dilute important admission findings. Conversely, structured electronic health record (EHR) foundation models such as CLMBR-T\citep{wornow2023ehrshot}, MOTOR-T\citep{steinberg2024motor} and EHRMamba\citep{fallahpour2025ehrmamba} model ordered sequences of medical codes, but leave out the clinical reasoning and examination findings written only in free text. In applications that use only a summary of observed events, the downstream classifier predicts outcomes directly from that summary without explicitly forecasting the intervening clinical events.

World models move beyond summarizing the past by learning state-transition dynamics to predict future states from observed history. Recent medical studies have explored this idea across several settings, including multi-decade diagnostic codes in Delphi-2M\citep{shmatko2025disease}, multimodal longitudinal health data in HealthFlux\citep{wang2026healthflux}, post-treatment tumor scans in MeWM\citep{yang2025mewm}, and patient representations across multiple hospitals or intensive care stays in APOLLO\citep{zhang2026virtualpatient} and Clin-JEPA\citep{yang2026clinjepa}. During an acute hospital stay, however, a patient's condition changes over hours to days through a continuous stream of clinical notes, test results and treatments. Building a world model for general inpatient care therefore requires both integrating narrative text with structured clinical events in one latent space and predicting multiple future events at inference, so that future states can directly guide downstream predictions.

Here we present \methodname, a medical world model that learns the dynamics of clinical trajectories during hospitalization and predicts future states in latent space at inference. Pretrained on more than two million inpatient stays and evaluated across internal and external cohorts (\textbf{Extended Data Table~\ref{tab:ed-benchmark-overview}}), \methodname represents each stay as a time-ordered sequence of heterogeneous clinical events, spanning patient history, diagnoses, clinical observations and interventions. Using a self-supervised joint-embedding predictive architecture (JEPA)\citep{assran2023ijepa}, a causal predictor summarizes the observed event history, estimates the time interval to the next clinical event, and predicts that event's representation in latent space. At any clinical decision point, repeating this step rolls out a multi-step trajectory of predicted future states that is combined with the observed history to form a unified patient representation. In latent space, \methodname separates 24 narrative and structured clinical domains and tracks how patient states evolve toward different outcomes. Compared with eight text-based, structured EHR and demographic models across 10 clinical task families, frozen representations from \methodname improve performance across tasks ranging from patient phenotyping and laboratory abnormality grading to prediction of inpatient and post-discharge outcomes. The largest gains occur for outcomes that unfold over several days, such as prolonged hospital stays. Beyond clinical prediction, \methodname also serves as a clinical search engine to find patients with similar clinical trajectories and retrieve candidate cohorts based on free-text eligibility criteria. Finally, comparing observed history alone with rollout-augmented representations, varying the number of rollout steps and swapping predicted futures between clinically matched patients show that predicting future states specifically drives patient-specific prognostic gains and improves 24-h discharge diagnosis prediction.

\section{Results}
\label{sec:results}

\subsection{Overview of \methodname}
\label{sec:results-overview}

\begin{figure}[!tp]
  \centering
  \includegraphics[width=\linewidth]{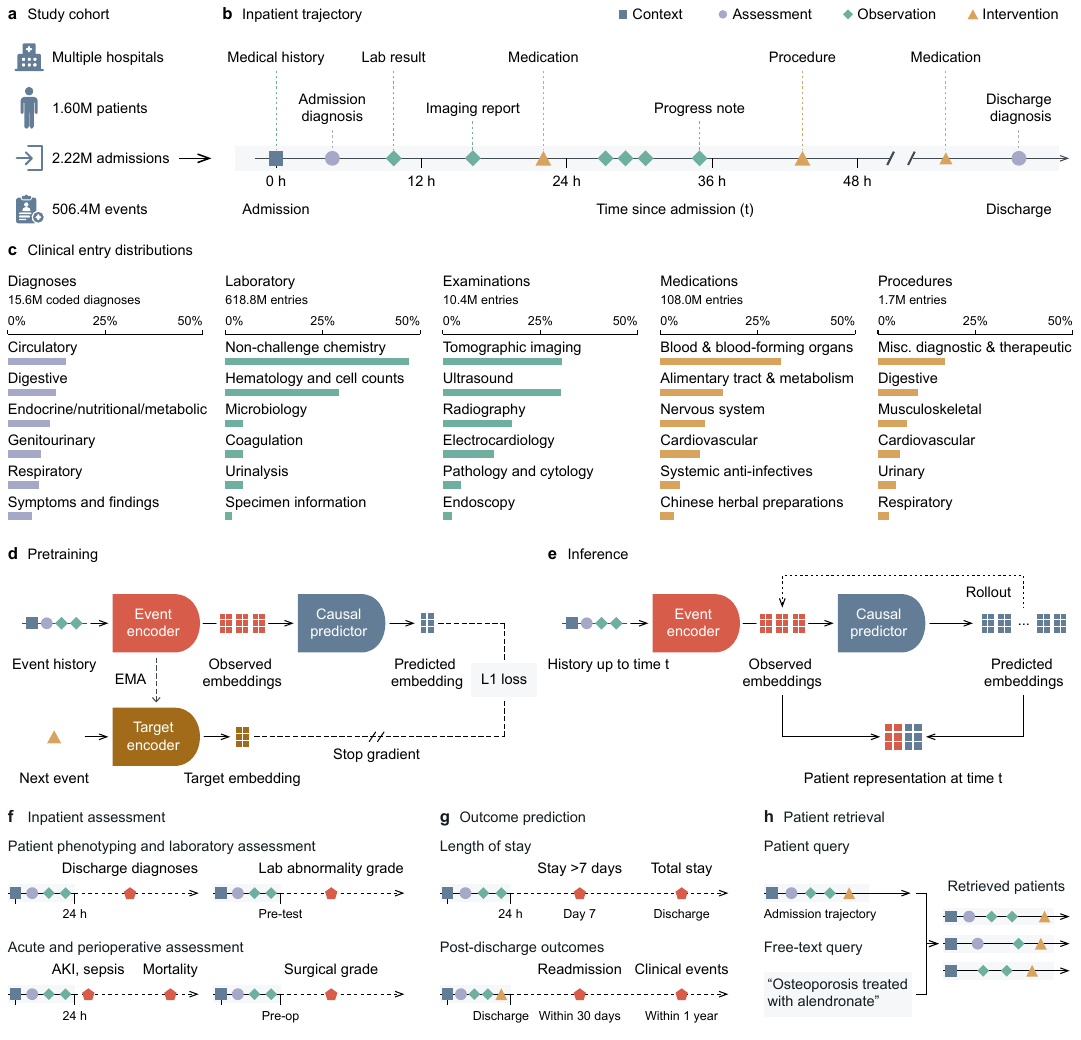}
  \caption{Overview of the inpatient cohort, \methodname and its clinical applications. \textbf{a}, The multi-center cohort comprises 1.60~million patients and 2.22~million admissions. \textbf{b}, An example inpatient trajectory shows the timing of clinical assessments, observations and interventions from admission to discharge. \textbf{c}, The six most frequent named categories in each modality. Bars show percentages of all entries in that modality (\textbf{Extended Data Table~\ref{tab:ed-modality-distribution}}). \textbf{d}, During pretraining, the causal predictor uses the observed event history to predict the next event embedding. The $L_1$ loss compares this prediction with the embedding from a target encoder updated by an exponential moving average (EMA) of the event encoder parameters. \textbf{e}, At inference, \methodname combines observed embeddings up to time $t$ with recursively predicted embeddings to represent the patient at $t$. \textbf{f}, Inpatient assessment covers discharge diagnoses, laboratory abnormalities, acute kidney injury (AKI), sepsis, in-hospital mortality and surgical grade. \textbf{g}, Outcome prediction covers length of stay, 30-day readmission and clinical events recorded within 1~year of discharge. \textbf{h}, Patient retrieval uses an inpatient trajectory or a free-text query to identify matching stays.
}
  \label{fig:overview}
\end{figure}

We assembled a multi-center inpatient corpus (\textbf{Fig.~\ref{fig:overview}a}). The pretraining corpus contained 2.09~million inpatient stays from 1.49~million patients. Across both cohorts, 45,086 supervised test records and 8,328 positive retrieval queries construct the curated evaluation set. These records come from 38,809 stays among 37,074 patients, spanning over 25 medical and surgical departments (\textbf{Extended Data Tables~\ref{tab:ed-cohort-demographics}--\ref{tab:ed-length-of-stay-distribution}}; \textbf{Methods}).

Clinical narratives, laboratory results and treatment orders become available at different times during a hospital stay. \methodname represents each stay as a single time-ordered sequence of heterogeneous clinical events (\textbf{Fig.~\ref{fig:overview}b}), integrating demographics and medical history, diagnoses, clinical observations (laboratory panels, vital signs, examination reports and progress notes) and interventions (medications and procedures); a single timestamped clinical event can encompass multiple structured entries, such as individual analytes within one laboratory panel. After mapping structured clinical concepts to standard concepts in the Observational Medical Outcomes Partnership (OMOP) Common Data Model\citep{reich2024ohdsi} and harmonizing examination records, the corpus spans 53,320 standardized concepts and 754.4~million clinical entries across five structured modalities (\textbf{Fig.~\ref{fig:overview}c} and \textbf{Extended Data Table~\ref{tab:ed-modality-distribution}}), alongside sequential clinical progress notes. The event encoder represents clinical text with a shared language backbone and categorical fields such as age and department with learned embeddings.
A causal trajectory predictor integrates these event embeddings with their recorded times to represent the patient's history. From this history, it first estimates the interval to the next event, then uses that estimate to predict the event's content embedding. During self-supervised pretraining, the recorded interval and the encoded content of the next event supervise these two predictions (\textbf{Fig.~\ref{fig:overview}d}). At inference, \methodname can extend the trajectory by appending each predicted embedding at its estimated time and repeating the prediction (\textbf{Fig.~\ref{fig:overview}e}).

We evaluated \methodname across 10 clinical task families grouped into four application domains in the internal and external cohorts (\textbf{Fig.~\ref{fig:overview}f--h}, \textbf{Extended Data Tables~\ref{tab:ed-benchmark-splits}--\ref{tab:ed-care-pathway-definitions}} and \textbf{Methods}). For patient phenotyping and laboratory assessment, we evaluated discharge diagnosis prediction at admission and 24~h, along with laboratory abnormality grading. Acute and perioperative assessment included separate predictions of acute kidney injury (AKI) and sepsis after the first 24~h, as well as prediction of surgical grade and in-hospital mortality. For length of stay and post-discharge outcomes, we evaluated prediction of prolonged hospital stays, total length of stay, 30-day readmission and clinical events within 1~year of discharge across ten endpoints. For cohort screening and clinical research, we assessed care-pathway retrieval across 18 prespecified care pathways (\textbf{Extended Data Tables~\ref{tab:ed-primary-baseline}--\ref{tab:ed-retrieval-external}}).

\begin{figure}[!tp]
  \centering
  \includegraphics[width=\linewidth,height=.72\textheight,keepaspectratio]{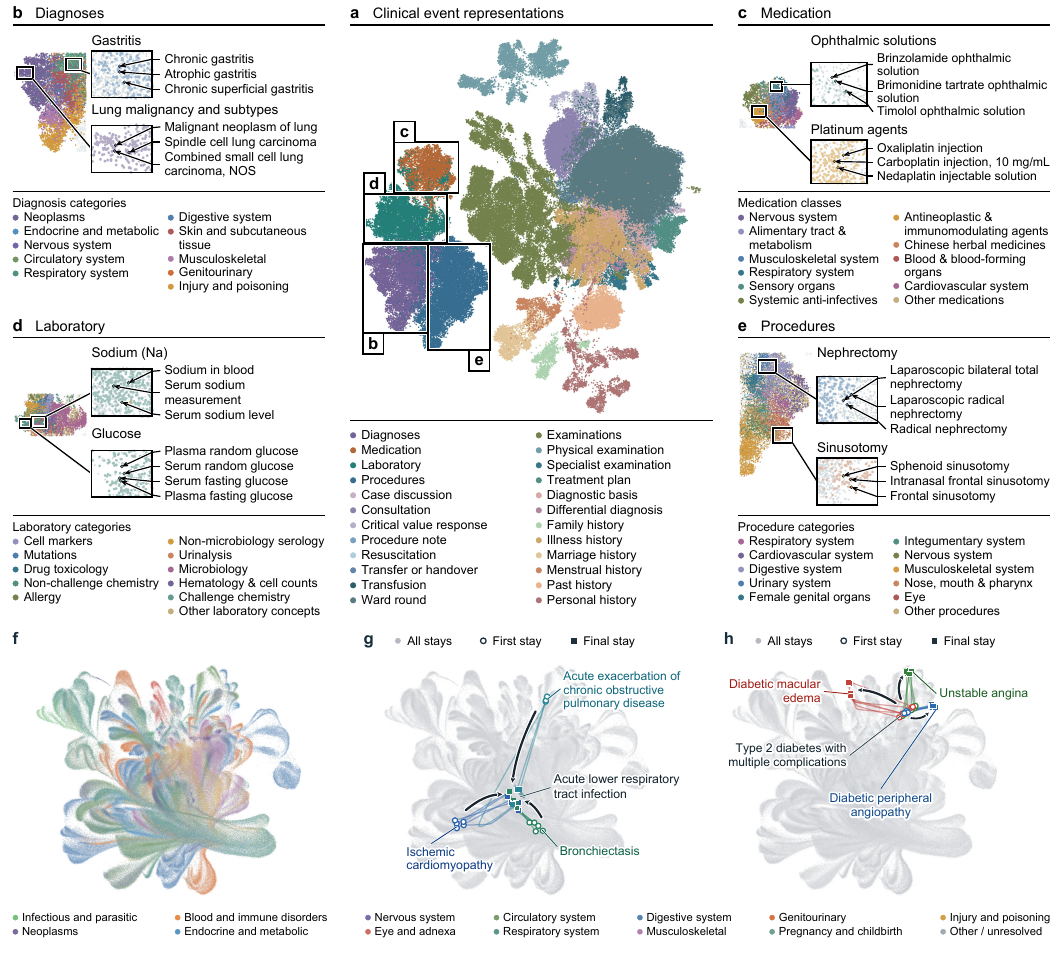}
  \caption{Clinical event representations and multi-stay trajectories. \textbf{a}, Uniform manifold approximation and projection (UMAP) of clinical event embeddings across 24 narrative and structured categories; boxes mark \textbf{b--e}. \textbf{b--e}, Semantic clustering in diagnoses (\textbf{b}, gastritis and lung malignancy subtypes), medications (\textbf{c}, antiglaucoma solutions and platinum agents), laboratory tests (\textbf{d}, sodium and glucose assays) and procedures (\textbf{e}, nephrectomies and sinusotomies), colored by category over other events in gray. \textbf{f--h}, Reference UMAP of inpatient stays colored by ICD-10 chapter (\textbf{f}) and individual multi-stay trajectories over all stays in gray: converging from ischemic cardiomyopathy, bronchiectasis or chronic obstructive pulmonary disease exacerbation toward acute lower respiratory tract infection (\textbf{g}), and diverging from complicated type~2 diabetes toward diabetic macular edema, unstable angina or diabetic peripheral angiopathy (\textbf{h}). Open circles, filled squares and curved arrows mark first stays, final stays and progression direction.}
  \label{fig:repr}
\end{figure}

\subsection{\methodname learns a multimodal clinical atlas and coherent patient trajectories}
\label{sec:results-repr}

For latent trajectory rollout to be clinically meaningful, the representation space must both organize multimodal clinical concepts into a clinician-aligned semantic atlas and structure patient states along coherent directions of disease progression. Across clinical events, \methodname naturally organized all 24 narrative and structured event categories into distinct functional regions without explicit domain masks or category supervision (\textbf{Fig.~\ref{fig:repr}a}), grouping baseline admission histories, physical examinations, diagnostic assessments, examination reports and ongoing inpatient course notes alongside compact regions for diagnoses, medications, laboratory tests and procedures.

Closer inspection of the four structured clinical domains showed that \methodname embeds clinically related concepts in close proximity across multiple levels of medical granularity (\textbf{Fig.~\ref{fig:repr}b--e}), with 74.2--87.1\% of nearest neighbors in the native embedding space belonging to the same clinical category (versus 9.5--18.0\% by chance). Within diagnoses (\textbf{Fig.~\ref{fig:repr}b}), related conditions clustered tightly by organ system and pathophysiology, bringing mucosal subtypes of gastritis (chronic, atrophic and chronic superficial gastritis) together within digestive disorders and co-localizing lung malignancies across histological subtypes (malignant neoplasm of lung, spindle cell lung carcinoma and combined small cell lung carcinoma) within neoplasms. Prescribed medications similarly grouped closely by therapeutic indication and mechanism of action (\textbf{Fig.~\ref{fig:repr}c}): topical antiglaucoma ophthalmic solutions (brinzolamide, brimonidine tartrate and timolol) clustered together despite belonging to distinct chemical classes, and platinum-based antineoplastic injections (oxaliplatin, carboplatin and nedaplatin) formed a tight cytotoxic neighborhood. Likewise, laboratory embeddings aligned with parent analytical divisions while pulling together synonymous or coupled measurements across specimen types and collection states, such as blood and serum sodium concepts and fasting or random plasma and serum glucose assays (\textbf{Fig.~\ref{fig:repr}d}). Procedural embeddings clustered interventions targeting the same organ across surgical approaches, closely grouping open and laparoscopic nephrectomies as well as sphenoid, frontal and intranasal frontal sinusotomies (\textbf{Fig.~\ref{fig:repr}e}).

Serving as building blocks for longitudinal modeling, these event representations were composed by the causal trajectory predictor into dynamic stay-level discharge states across organ-system phenotypes and tracked how individual patients evolve across consecutive stays (\textbf{Fig.~\ref{fig:repr}f--h}). Trajectories that began with ischemic cardiomyopathy, bronchiectasis or an acute exacerbation of chronic obstructive pulmonary disease converged in the region associated with acute lower respiratory tract infection (\textbf{Fig.~\ref{fig:repr}g}). Conversely, patients initially discharged with type~2 diabetes with multiple complications diverged over subsequent stays toward distinct downstream organ-system complications, including diabetic macular edema, unstable angina and diabetic peripheral angiopathy (\textbf{Fig.~\ref{fig:repr}h}), with divergence also observed in the unprojected latent state space. Within individual stays, rolling out eight clinical steps autonomously from a pre-discharge cutoff separated recovery from deterioration trajectories (out-of-fold AUROC rising from 0.749 at cutoff to 0.830 across adverse outcomes and from 0.873 to 0.977 for critical decompensation; $N=501$ stays; \textbf{Extended Data Fig.~\ref{fig:ed-rollout-traj}a}) and reproduced state shifts across pulmonary, cardiovascular, digestive and malignant stays (window-level $r=0.935$ and $0.882$ along the two shift axes; $N=830$ stays; \textbf{Extended Data Fig.~\ref{fig:ed-rollout-traj}b}). In the unprojected latent space ($N=1{,}171$ validation windows from 867 patients), rolled-out trajectories closely tracked each patient's cumulative future state (cosine similarity rising from 0.792 to 0.960) and step-wise displacement direction (0.678--0.831 versus 0.171--0.225 for unmatched-patient controls; \textbf{Extended Data Fig.~\ref{fig:ed-rollout-traj}c}). The resulting representations capture relationships among clinical concepts and changes in patient state over time.

\subsection{\methodname predicts discharge diagnoses and laboratory abnormalities}
\label{sec:results-phenotyping}

For discharge diagnosis prediction and laboratory abnormality grading, we compared frozen \methodname representations with eight baselines spanning demographics, structured EHR sequence models and clinical or general text encoders in both cohorts (\textbf{Extended Data Tables~\ref{tab:ed-primary-baseline}--\ref{tab:ed-retrieval-external}}; \textbf{Methods}). Across tasks, these comparators revealed a consistent modality trade-off: structured-code models struggled early in a stay when diagnostic and billing codes are sparse and clinical reasoning resides mainly in free text, whereas static text encoders plateaued or degraded as multi-day ward notes accumulated.

\begin{figure}[!tp]
  \centering
  \includegraphics[width=\linewidth]{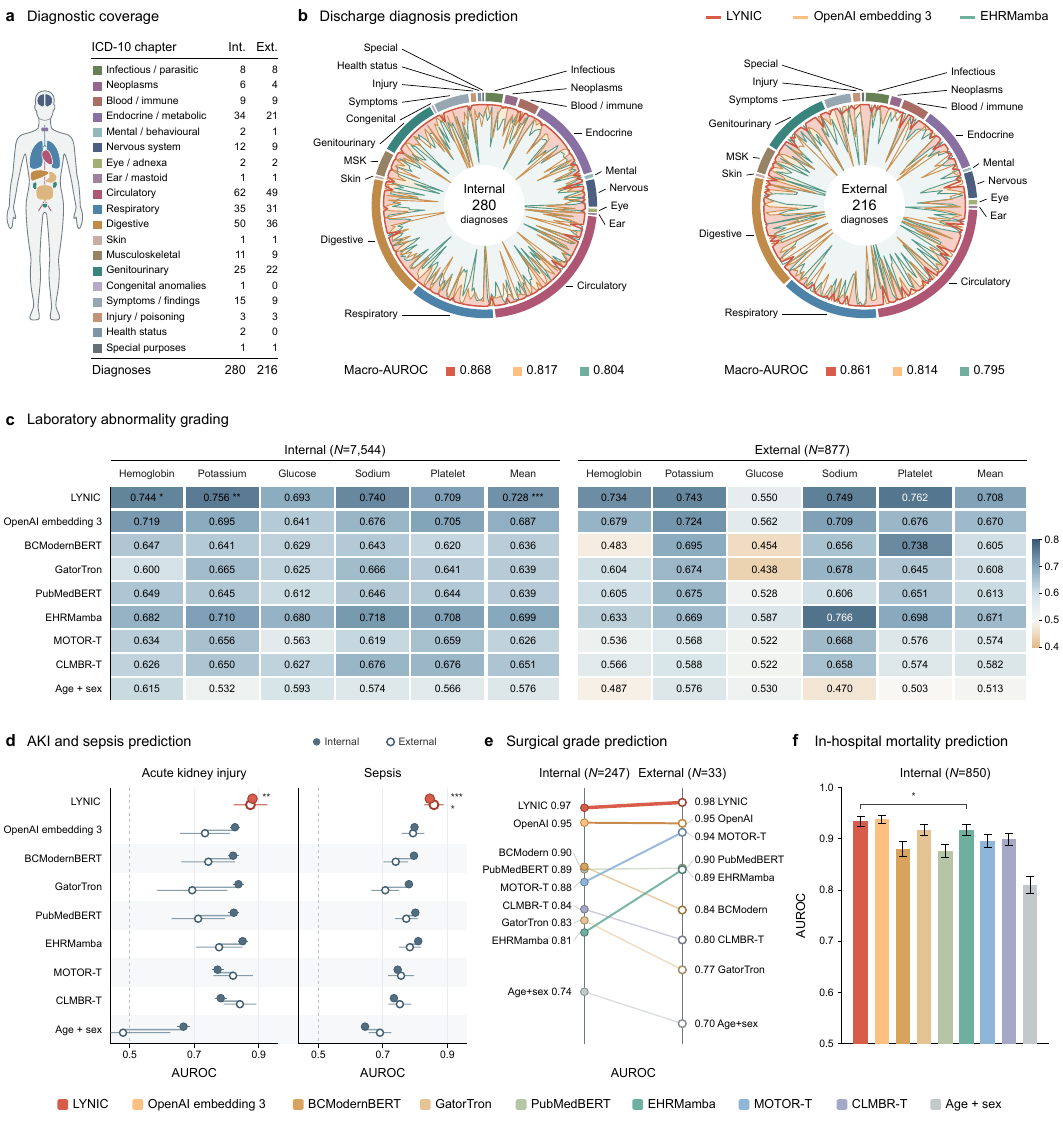}
  \caption{Diagnostic assessment and clinical prediction during hospitalization. \textbf{a}, Diagnostic coverage by ICD-10 chapter for 280 distinct discharge diagnoses in the internal cohort and 216 in the external cohort. \textbf{b}, Discharge diagnosis prediction 24~h after admission. Each spoke compares \methodname, OpenAI embedding 3 and EHRMamba for one diagnosis. The radial scale runs from 0.60 to the highest AUROC for that diagnosis. Values below 0.60 appear on the inner ring. \textbf{Extended Data Tables~\ref{tab:ed-primary-diseases} and~\ref{tab:ed-primary-diseases-external}} list the 20 most frequent diagnoses per cohort. \textbf{c}, Laboratory abnormality grading before blood collection. The heatmap compares nine models across five blood tests in the internal ($N=7{,}544$) and external ($N=877$) cohorts. The columns show macro-AUROC across four severity grades (normal to severe) for each test and the mean across tests (\textbf{Extended Data Tables~\ref{tab:ed-lab-grading-internal} and~\ref{tab:ed-lab-grading-external}}). \textbf{d}, AKI and sepsis prediction. Circles show AUROC for acute kidney injury (AKI) defined by KDIGO criteria and sepsis defined by Sepsis-3 criteria after the first 24~h in the internal (filled, $N=3{,}424$) and external (open, $N=490$) cohorts (\textbf{Extended Data Tables~\ref{tab:ed-onset-internal} and~\ref{tab:ed-onset-external}}). \textbf{e}, Surgical grade prediction (grades 3--4 versus 1--2) using admission data and records from the 24~h before surgery. Lines connect each model's AUROCs in the internal ($N=247$) and external ($N=33$) cohorts (\textbf{Extended Data Table~\ref{tab:ed-escalation}}). \textbf{f}, In-hospital mortality prediction from the first 24~h of records in the internal cohort ($N=850$, \textbf{Extended Data Table~\ref{tab:ed-mortality}}). In \textbf{c--f}, $N$ denotes test records. Error bars in \textbf{d,f} show $\pm$1 bootstrap s.d. Asterisks denote two-sided paired bootstrap comparisons of \methodname with the best comparator for each measure and cohort in \textbf{c,d} and with EHRMamba in \textbf{f} ($^{*}P<0.05$, $^{**}P<0.01$, $^{***}P<0.001$).}
  \label{fig:early}
\end{figure}

In discharge diagnosis prediction evaluated on test records from the same stays at 0 and 24~h across 280 deduplicated internal diagnoses and 216 external diagnoses (\textbf{Fig.~\ref{fig:early}a,b} and \textbf{Extended Data Tables~\ref{tab:ed-primary-baseline}--\ref{tab:ed-primary-diseases-external}}), structured sequence models such as EHRMamba\citep{fallahpour2025ehrmamba} initially performed near the demographic baseline (mean macro-AUROC 0.620 versus 0.616) before recovering once first-day laboratory and medication orders accumulated (0.799). Conversely, static text encoders such as OpenAI embedding 3\citep{openai2024embedding} and BCModernBERT\citep{sounack2025modernbert} captured initial admission narratives well, but lost precision--recall performance as routine ward notes accrued (the mean macro-averaged area under the precision--recall curve (macro-AUPRC) for OpenAI embedding 3 fell from 0.209 to 0.182). By contrast, \methodname outperformed all eight comparators in both cohorts at both cutoffs, improving from a mean macro-AUROC of 0.857 at admission to 0.864 at 24~h (versus 0.815 for OpenAI embedding 3). Across individual discharge diagnoses at 24~h, \methodname surpassed both OpenAI embedding 3 and EHRMamba on 233 of 280 diagnoses in the internal cohort (macro-AUROC 0.868 versus 0.817 and 0.804) and 141 of 216 diagnoses in the external cohort (0.861 versus 0.814 and 0.795; \textbf{Fig.~\ref{fig:early}a,b}).

We next tested whether records available before each blood draw could predict the severity of laboratory abnormalities across five routine blood tests (\textbf{Fig.~\ref{fig:early}c} and \textbf{Extended Data Tables~\ref{tab:ed-lab-grading-internal} and \ref{tab:ed-lab-grading-external}}). Across cohorts, \methodname achieved the highest mean macro-AUROC and macro-F1 (mean macro-AUROC 0.718 versus 0.685 for EHRMamba and 0.679 for OpenAI embedding 3; macro-F1 0.357 versus 0.280 for OpenAI embedding 3), with consistent improvements across hemoglobin, potassium, glucose, sodium and platelet grading in the internal cohort and reliable transfer to the external cohort. Encoding clinical narratives alongside numerical trends in sequence therefore avoids the trade-off between early narrative richness and sequential structured precision.

\subsection{\methodname predicts clinical deterioration, surgical grade and in-hospital mortality}
\label{sec:results-acute}

We tested whether frozen \methodname representations could predict clinical deterioration and in-hospital mortality from early inpatient records and surgical grade from preoperative records (\textbf{Fig.~\ref{fig:early}d--f}).

When predicting AKI and sepsis from the first 24~h of inpatient records (\textbf{Fig.~\ref{fig:early}d} and \textbf{Extended Data Tables~\ref{tab:ed-onset-internal} and \ref{tab:ed-onset-external}}), \methodname outperformed all comparators in both cohorts. Across cohorts, mean AUROC reached 0.865 (0.877 for AKI and 0.852 for sepsis), compared with 0.805 for EHRMamba and 0.788 for OpenAI embedding 3. The margin was even larger in precision--recall performance, which matters directly for limiting false alarms during bedside monitoring: mean AUPRC reached 0.542 versus 0.440 for EHRMamba and 0.392 for OpenAI embedding 3 (0.633 versus 0.553 and 0.530 internally; 0.451 versus 0.327 and 0.253 externally). Comparing the two hospitals showed why combining text with structured event sequences helps here. In the external cohort, every text encoder dropped sharply on AKI (OpenAI embedding 3 fell from 0.826 to 0.733, and the clinical text encoders dropped by 0.077 to 0.143), whereas structured-code models such as CLMBR-T (0.842) and MOTOR-T (0.820) held up better because early renal injury leaves clear signals in laboratory and medication records. On external sepsis, the pattern reversed: CLMBR-T (0.753) and MOTOR-T (0.756) trailed OpenAI embedding 3 (0.794), reflecting how early infection signs often appear in bedside notes before organ dysfunction is coded. Reading both streams in time order allowed \methodname to hold steady across hospitals on both endpoints (internal versus external AUROC: 0.881 versus 0.874 for AKI, and 0.846 versus 0.859 for sepsis).

For surgical grade prediction, models distinguished grade 3--4 operations from grade 1--2 procedures using admission data and records from the 24~h before surgery, after manual review removed explicit mentions of the planned operation or surgical grade from preoperative notes (\textbf{Fig.~\ref{fig:early}e} and \textbf{Extended Data Table~\ref{tab:ed-escalation}}). \methodname reached AUROCs of 0.974 internally (AUPRC 0.953) and 0.981 externally (AUPRC 0.989), ahead of OpenAI embedding 3 in both cohorts (0.955 and 0.954; AUPRC 0.914 and 0.972). Other baselines were weaker and swung more widely between hospitals (for example, EHRMamba moved from 0.813 internally to 0.894 externally, and GatorTron fell from 0.829 to 0.765). Once direct procedure names are removed, cues to operative complexity sit mainly in imaging reports, clinical assessments and preoperative notes, which explains why OpenAI embedding 3 led the other baselines internally. Pairing those notes with structured preoperative labs and preparation orders let \methodname distinguish higher-grade from lower-grade procedures more reliably in both cohorts.

For in-hospital mortality prediction from the first 24~h in the internal cohort (850 test records; \textbf{Fig.~\ref{fig:early}f} and \textbf{Extended Data Table~\ref{tab:ed-mortality}}), \methodname performed comparably to OpenAI embedding 3 (AUROC 0.934 versus 0.938; AUPRC 0.816 versus 0.832), while outperforming structured sequence models including EHRMamba (AUROC 0.917, $P<0.05$; AUPRC 0.774), CLMBR-T (0.899) and MOTOR-T (0.895), as well as the clinical text encoders (AUROC 0.876--0.917). Unlike post-24-h AKI and sepsis, early mortality risk can sometimes be inferred from presentation: severe baseline acuity is usually indicated in admission notes, so a strong general text encoder can capture the early signal. Across these three tasks, \methodname matched the strongest text baseline when risk was already visible in first-day notes, and opened its widest margins when early warning required reading notes alongside structured laboratory and treatment trajectories across hospitals.

\subsection{\methodname predicts length of stay and post-discharge outcomes}
\label{sec:results-operations}

\begin{figure}[!tp]
  \centering
  \includegraphics{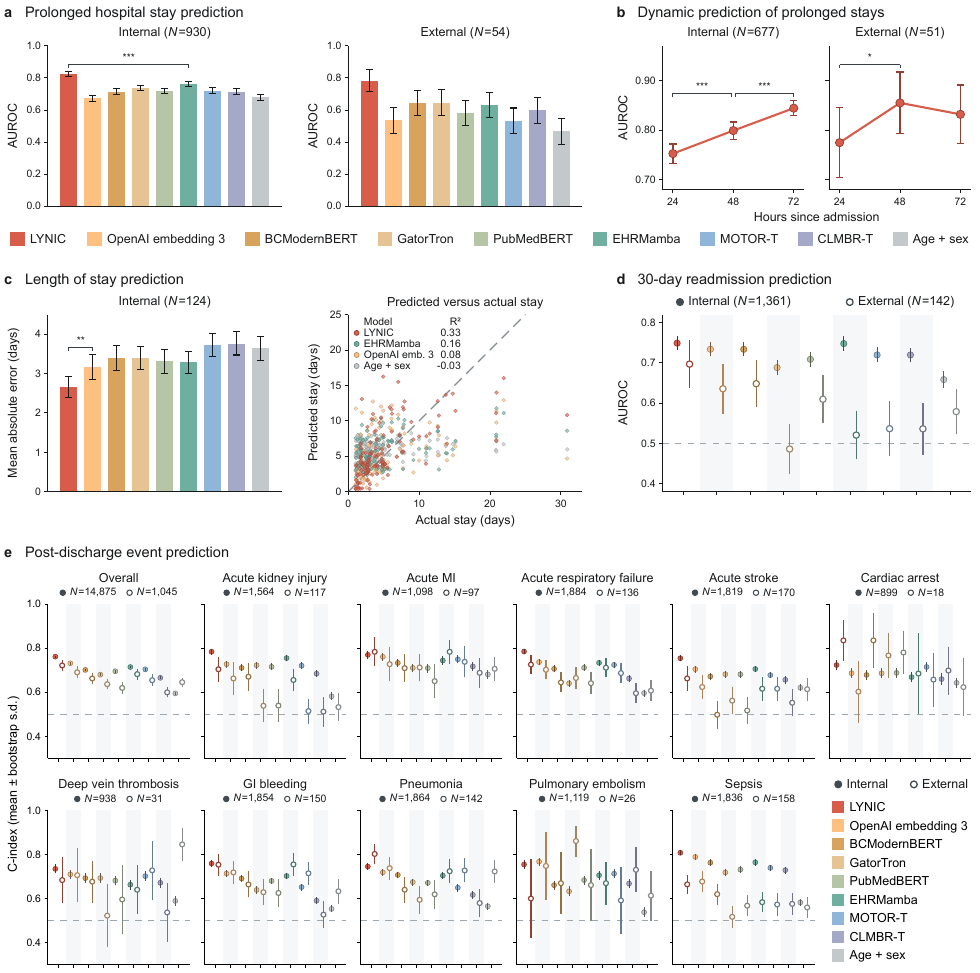}
  \caption{Prediction of length of stay and post-discharge outcomes.
  \textbf{a}, AUROC for predicting stays longer than 7~days using the first 24~h of records (\textbf{Extended Data Table~\ref{tab:ed-stay-classification}}). The bracket compares \methodname with EHRMamba in the internal cohort.
  \textbf{b}, AUROC for the same frozen \methodname model at 24, 48 and 72~h after admission among stays longer than 72~h. Brackets mark significant differences between adjacent time points.
  \textbf{c}, Length of stay predicted from the first 24~h for 124 internal stays (\textbf{Extended Data Table~\ref{tab:ed-stay-regression-internal}}). The bracket compares mean absolute error for \methodname and OpenAI embedding 3. The diagonal marks exact agreement between predicted and observed durations.
  \textbf{d}, AUROC for 30-day readmission predicted at discharge (\textbf{Extended Data Table~\ref{tab:ed-readmission}}). MOTOR-T and CLMBR-T each scored 907 of 930 internal stays in \textbf{a} and 1,351 of 1,361 in \textbf{d}.
  \textbf{e}, Post-discharge event prediction. One-year concordance ($C$-index) for each clinical endpoint and the unweighted mean across ten endpoints (Overall) (\textbf{Extended Data Tables~\ref{tab:ed-disease-tte-internal} and \ref{tab:ed-disease-tte-external}}). $N$ counts test records per cohort. The totals under Overall sum these counts across endpoints, so a stay may contribute more than once. MI, myocardial infarction. GI, gastrointestinal.
  Both legends give the left-to-right model order for the bars in \textbf{a} and \textbf{c} and the point pairs in \textbf{d} and \textbf{e}. In \textbf{d} and \textbf{e}, filled and open circles denote the internal and external cohorts, respectively. Dashed lines mark 0.5. Error bars show $\pm$1 bootstrap s.d. around the mean. In \textbf{a}--\textbf{c}, asterisks indicate $P$ values from two-sided paired patient-level bootstrap tests ($^{*}P<0.05$, $^{**}P<0.01$, $^{***}P<0.001$).}
  \label{fig:operations}
\end{figure}

We evaluated whether \methodname could predict length of stay and post-discharge outcomes to inform bed scheduling, diagnosis-related group (DRG) cost management, discharge planning and follow-up (\textbf{Fig.~\ref{fig:operations}}). Predicting length of stay from the first 24~h is a particularly stringent test of trajectory modeling because first-day records rarely state expected discharge dates; total length of stay reflects the pace of physiological recovery and treatment response over subsequent days.

When predicting prolonged hospital stays ($>7$~days) from the first 24~h of records, \methodname achieved its widest margins over all comparators, reaching a mean AUROC of 0.804 across cohorts (0.824 internal and 0.783 external) compared with 0.696 for EHRMamba and 0.603 for OpenAI embedding 3 (\textbf{Fig.~\ref{fig:operations}a} and \textbf{Extended Data Table~\ref{tab:ed-stay-classification}}). The strongest comparators were EHRMamba in the internal cohort (AUROC 0.761, $P<0.001$ versus \methodname) and GatorTron in the external cohort (AUROC 0.646, $P=0.133$ versus \methodname).
Because hospital care evolves over days rather than remaining fixed at admission, a trajectory model should revise its risk estimate as new clinical records accrue. To test dynamic state updating, we evaluated the same frozen \methodname model at 24, 48 and 72~h on the subset of test stays lasting more than 72~h (\textbf{Fig.~\ref{fig:operations}b}). Across these identical stays, mean AUROC rose from 0.764 at 24~h to 0.827 at 48~h (paired bootstrap $P=0.0035$) and reached 0.838 at 72~h. Discrimination improved monotonically through 72~h in the internal cohort (0.753 at 24~h, 0.799 at 48~h and 0.844 at 72~h; both adjacent steps $P<0.001$) and rose between 24 and 48~h in the external cohort (0.775 to 0.855, $P=0.046$; 0.832 at 72~h).

To predict length of stay in days, we used the same first-day window for 124 internal test records (\textbf{Fig.~\ref{fig:operations}c} and \textbf{Extended Data Table~\ref{tab:ed-stay-regression-internal}}). \methodname reduced mean absolute error to 2.66~days ($R^2 = 0.33$) versus 3.17--3.77~days across baselines ($P=0.0047$ versus 3.17~days for OpenAI embedding 3; $R^2 = 0.16$ for EHRMamba and 0.08 for OpenAI embedding 3). Length of stay estimates from \methodname tracked the observed values across short and extended hospitalizations (\textbf{Fig.~\ref{fig:operations}c}, right).

At discharge, \methodname also ranked highest on 30-day readmission prediction in both cohorts (mean AUROC 0.723, 0.749 internal and 0.697 external, versus 0.691 for BCModernBERT and 0.634 for EHRMamba; \textbf{Fig.~\ref{fig:operations}d} and \textbf{Extended Data Table~\ref{tab:ed-readmission}}), maintaining stable discrimination in the external cohort where structured sequence models dropped near chance (0.521 for EHRMamba, 0.537 for MOTOR-T and 0.536 for CLMBR-T). In addition to 30-day readmission, we evaluated time to the first recorded event within 1~year of discharge for each of ten major cardiovascular, thromboembolic, hemorrhagic, renal, respiratory and infectious endpoints (\textbf{Fig.~\ref{fig:operations}e} and \textbf{Extended Data Tables~\ref{tab:ed-disease-tte-internal} and \ref{tab:ed-disease-tte-external}}). \methodname achieved the highest overall concordance in both cohorts, reaching a mean $C$-index of 0.742 (0.762 internal and 0.722 external) versus 0.711 for OpenAI embedding 3 (0.732 internal and 0.691 external) and 0.698 for EHRMamba (0.715 internal and 0.682 external). Across individual endpoints, \methodname achieved the highest concordance on nine of the ten endpoints in the internal cohort (including 0.808 for sepsis, 0.785 for acute respiratory failure and 0.784 for acute kidney injury) and ranked first or tied for first on six of the ten endpoints in the external cohort (including 0.802 for pneumonia, 0.784 for acute myocardial infarction and 0.726 for acute respiratory failure).

\subsection{Frozen representations enable care-pathway retrieval and cohort screening}
\label{sec:results-stratification}

\begin{figure}[!tp]
  \centering
  \includegraphics[width=\linewidth]{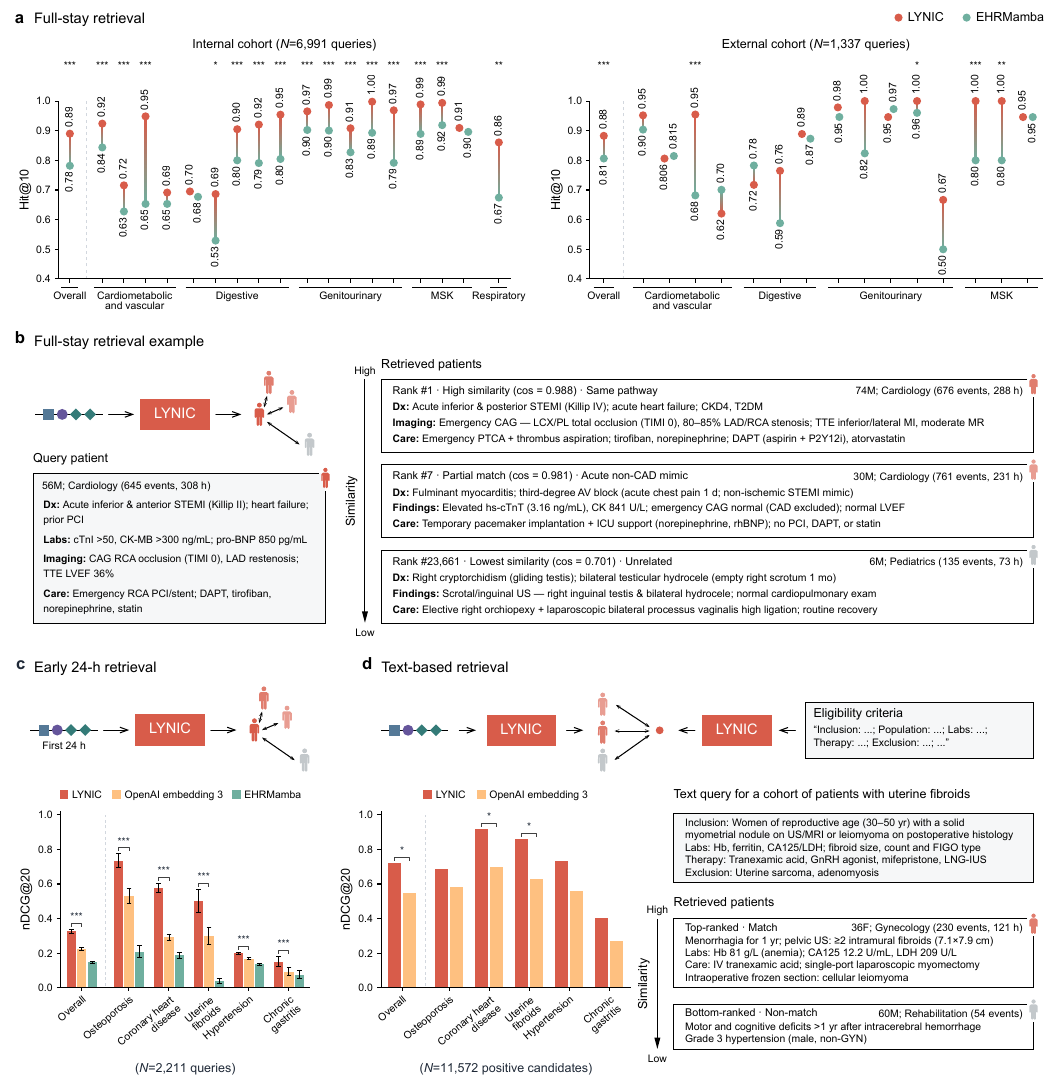}
  \caption{Care-pathway retrieval and cohort screening using free-text eligibility criteria.
\textbf{a}, Full-stay care-pathway retrieval ($\mathrm{Hit}@10$) comparing \methodname (coral) and EHRMamba (teal) across organ-system pathway groups in the internal cohort (left; 18 pathways, $N=6{,}991$ queries) and the external cohort (right; 15 pathways, $N=1{,}337$ queries). Results for all eight representation models (excluding the Age + Sex demographic baseline) are reported in \textbf{Extended Data Tables~\ref{tab:ed-retrieval-internal} and \ref{tab:ed-retrieval-external}}. Overall points show macro-averaged $\mathrm{Hit}@10$ across the plotted pathways in each cohort. Asterisks indicate differences in $\mathrm{Hit}@10$ between \methodname and EHRMamba (two-sided paired bootstrap tests, $^{*}P<0.05$, $^{**}P<0.01$, $^{***}P<0.001$).
\textbf{b}, Representative full-stay retrieval example from the internal coronary heart disease pathway. Retrieved stays illustrate a full match (rank~1), a partial match (rank~7) and an unrelated stay (rank~23,661).
\textbf{c}, Early 24-h retrieval. Top: workflow querying prior discharged stays using only admission background and events recorded within the first 24~h of a new stay. Bottom: per-query $\mathrm{nDCG}@20$ overall and across five representative diseases ($N=2{,}211$ queries) comparing \methodname, OpenAI embedding 3 and EHRMamba. Bars show means, error bars show 95\% bootstrap confidence intervals and brackets indicate significant differences between \methodname and OpenAI embedding 3 (two-sided paired $t$-tests, $^{***}P<0.001$).
\textbf{d}, Text-based retrieval. Top: workflow encoding free-text eligibility criteria with the \methodname event encoder to rank full-stay trajectories. Bottom left: $\mathrm{nDCG}@20$ overall and across the same five diseases ($N=11{,}572$ candidates meeting disease-specific eligibility criteria across galleries of 46,981 to 48,444 stays per disease) comparing \methodname with OpenAI embedding 3 ($^{*}P<0.05$; one-sided exact paired sign test overall, $P=0.031$; one-sided paired candidate-level bootstrap tests per disease). Bottom right, an example of uterine fibroids retrieval showing the eligibility criteria and the highest- and lowest-ranked candidate stays.}
  \label{fig:stratification}
\end{figure}

We next evaluated whether frozen \methodname representations support clinical research and cohort screening by retrieving phenotypically matched stays defined by disease state and standard-of-care treatment trajectories. Selecting patient cohorts by diagnostic codes alone often conflates stays with divergent disease severity and treatment histories. In zero-shot full-stay care-pathway retrieval across 18 pathways in the internal cohort and 15 in the external cohort (55,207 retrieval records, including 8,328 positive queries and 46,879 shared negative candidates), cosine similarity in \methodname's frozen representation space achieved the highest overall accuracy in both cohorts (mean $\mathrm{Hit}@10$ of 0.886 across cohorts, 0.890 internal and 0.883 external, versus 0.848 for OpenAI embedding 3 and 0.794 for EHRMamba; mean normalized discounted cumulative gain at rank 20 ($\mathrm{nDCG}@20$) of 0.464 versus 0.425; \textbf{Fig.~\ref{fig:stratification}a} and \textbf{Extended Data Tables~\ref{tab:ed-retrieval-internal} and \ref{tab:ed-retrieval-external}}). Across organ-system pathway groups, \methodname exceeded EHRMamba on all 18 internal pathways (overall $\mathrm{Hit}@10$ 0.89 versus 0.78 across 6,991 queries) and maintained higher overall accuracy in the external cohort (0.88 versus 0.81 across the 15 external pathways; $N=1{,}337$).

A full-stay retrieval example from the internal coronary heart disease pathway illustrates how \methodname orders 23,661 candidate stays by clinical trajectory rather than surface symptoms (\textbf{Fig.~\ref{fig:stratification}b}). Starting from a patient admitted to cardiology with acute ST-elevation myocardial infarction (STEMI), heart failure and total right coronary occlusion treated with emergency percutaneous coronary intervention (PCI), intensive antithrombotic therapy and vasopressor support, the top-ranked stay (rank 1, cosine similarity 0.988) was another acute STEMI complicated by acute heart failure and total coronary occlusion managed with emergency percutaneous transluminal coronary angioplasty, thrombus aspiration and the same antithrombotic and vasopressor regimen. At rank 7 (cosine similarity 0.981), \methodname surfaced an instructive acute mimic: a younger patient presenting with acute chest pain, markedly elevated cardiac enzymes, emergency coronary angiography and intensive vasopressor support whose coronaries proved normal with preserved ventricular function, resolving as fulminant myocarditis with third-degree atrioventricular block managed by temporary pacing without PCI or antiplatelet therapy. By contrast, the lowest-ranked stay (rank 23,661, cosine similarity 0.701) was an unrelated elective pediatric admission for cryptorchidism and hydrocele repair.

We further evaluated two clinically realistic screening regimes across five representative diseases: osteoporosis, coronary heart disease, uterine fibroids, hypertension and chronic gastritis (\textbf{Fig.~\ref{fig:stratification}c,d}). In early 24-h retrieval, querying prior discharged stays using only admission background and events from the first 24~h of a new stay ($N=2{,}211$ queries), \methodname outperformed both OpenAI embedding 3 and EHRMamba overall and in every disease (overall $\mathrm{nDCG}@20$ 0.327 versus 0.223 and 0.146, both with $P<0.001$; \textbf{Fig.~\ref{fig:stratification}c}), reaching 0.736 in osteoporosis, 0.579 in coronary heart disease and 0.504 in uterine fibroids. In text-based cohort retrieval, encoding free-text eligibility criteria (combining inclusion diagnosis, imaging or pathology findings, target population, laboratory workup, standard therapies and exclusions) directly with the \methodname event encoder against full-stay candidate pools, \methodname achieved higher $\mathrm{nDCG}@20$ than OpenAI embedding 3 across all five diseases (overall 0.720 versus 0.548, one-sided exact paired sign test $P=0.031$; \textbf{Fig.~\ref{fig:stratification}d}), with the largest gains in uterine fibroids (0.859 versus 0.631) and coronary heart disease (0.918 versus 0.699).

In the uterine fibroids text-retrieval example (\textbf{Fig.~\ref{fig:stratification}d}, bottom right), the retrieved stay satisfied each component of the eligibility criteria across demographics, menorrhagia presentation, pelvic ultrasound fibroid findings, anemia and tumor-marker workup, intravenous tranexamic acid, single-port laparoscopic myomectomy and confirming intraoperative pathology, whereas the bottom-ranked candidate was an unrelated male post-stroke rehabilitation stay. One frozen representation can therefore serve retrospective pathway matching, simulated first-day screening and free-text eligibility retrieval without task-specific retraining.

\subsection{Latent future rollout drives patient-specific gains on multi-day prognostic endpoints}
\label{sec:results-rollout}

To test whether \methodname's prognostic gains arise directly from rolling out future clinical states rather than from stronger encoding of past records alone, we isolated the contribution of predicted future representations across rollout horizons from $k=0$ (observed history only) to $k=16$ predicted events at fixed clinical cutoffs (\textbf{Extended Data Fig.~\ref{fig:rollout}a} and \textbf{Extended Data Table~\ref{tab:ed-rollout-steps}}). Averaged across tasks and cohorts, the overall benchmark index rose monotonically from 0.7776 at $k=0$ to a peak of 0.7860 at $k=8$ ($+0.83$ percentage points, paired bootstrap 95\% CI, 0.11 to 1.52 percentage points, $P=0.024$) before tapering to 0.7836 at $k=16$, consistent with accumulating forecast uncertainty over longer extrapolation horizons.

Stratifying horizon effects by task revealed a sharp functional dissociation between anticipatory outcomes and near-term acuity endpoints (\textbf{Extended Data Fig.~\ref{fig:rollout}a}). At $k=8$, the largest gains occurred in multi-day trajectory endpoints---most prominently prolonged hospital stay prediction ($+5.60$ percentage points in AUROC) and 30-day readmission ($+2.19$ percentage points)---alongside smaller gains in laboratory abnormality grading ($+0.51$ points) and discharge diagnosis prediction at admission ($+0.49$ points) and 24~h ($+0.43$ points). By contrast, tasks governed largely by immediate clinical state or proximal deterioration, including prediction of AKI and sepsis, surgical grade, in-hospital mortality and continuous length of stay, varied minimally across rollout depths. Latent rollout thus selectively benefits endpoints that depend on unfolding multi-day care trajectories rather than providing a uniform, task-agnostic boost.

Dissecting clinical context windows with and without latent rollout in the external cohort further clarified how trajectory forecasting supports early diagnostic reasoning (\textbf{Extended Data Fig.~\ref{fig:rollout}b}). Incorporating the first 24~h of inpatient events consistently improved discrimination over admission background alone. Crucially, however, rolling out predicted future states from admission background alone (macro-AUROC 0.849) nearly matched the performance obtained from admission plus 24~h of observed records without rollout (0.854), while combining both reached 0.861. Extrapolating plausible clinical evolution in latent space can therefore partially compensate for unobserved near-term diagnostic evolution before first-day test results and interventions are recorded.

Finally, we examined whether rolled-out future representations encode individualized patient trajectories rather than a generic diagnosis-level prior (\textbf{Extended Data Fig.~\ref{fig:rollout}c,d}). We paired patients matched on admission diagnosis, clinical department, age group and sex, held each patient's observed history and ground-truth outcome fixed, and swapped their predicted future representations under the same frozen downstream model (\textbf{Extended Data Fig.~\ref{fig:rollout}c}). Across pooled matched pairs, replacing a patient's own rolled-out future with that of a clinically matched peer sharply degraded discrimination on every evaluated task (\textbf{Extended Data Fig.~\ref{fig:rollout}d}): the AUROC for prolonged hospital stays rose from 0.78 with observed history to 0.95 with the patient's own predicted future before dropping to 0.63 under future exchange ($P=0.001$), with significant own-versus-matched declines likewise observed for 30-day readmission (0.76 to 0.67, $P=0.032$) and laboratory abnormality grading (0.75 to 0.68, $P=0.002$), demonstrating that latent rollout captures patient-specific forward dynamics beyond shared baseline phenotypes.

\section{Discussion}
\label{sec:discussion}

We developed \methodname as a medical world model for inpatient care. Across both cohorts, frozen \methodname representations support patient phenotyping, laboratory abnormality grading and cohort screening. They also enable prediction of clinical deterioration, surgical grade, in-hospital mortality, length of stay and post-discharge outcomes. Across the benchmark, the largest gains over structured sequence models such as EHRMamba and static text encoders emerged on tasks requiring multi-day trajectory extrapolation, such as predicting prolonged hospital stays and identifying patients at risk of acute kidney injury or sepsis after the first 24~h, while matching top structured models on internal 30-day readmission and preserving discrimination in the external cohort, where code-based models performed less well.

Whereas earlier medical world models and longitudinal representation learners focused on population-scale diagnostic codes\citep{shmatko2025disease}, periodic screening biomarkers\citep{wang2026healthflux}, targeted imaging\citep{yang2025mewm} or narrower clinical settings\citep{zhang2026virtualpatient,yang2026clinjepa}, general inpatient care requires integrating free-text clinical reasoning with irregularly timed tests and interventions as a stay unfolds. By jointly unifying multimodal text and structured clinical events in chronological order and learning to forecast subsequent events in latent space, \methodname organizes 24 clinical domains and diagnostic trajectories in a shared representation space (\textbf{Fig.~\ref{fig:repr}}).

Isolating observed history alone from rollout-augmented representations clarifies why latent trajectory projection improves downstream prognosis without requiring additional clinical inputs at test time (\textbf{Extended Data Fig.~\ref{fig:rollout}} and \textbf{Extended Data Table~\ref{tab:ed-rollout-steps}}). A lightweight probe operating on a static history vector must map early-stay observations directly to distant outcomes in one step. Autoregressive rollout in representation space instead unfolds the nonlinear physiological and care dynamics learned during pretraining into an explicit multi-step future trajectory, giving downstream predictors forward-looking clinical context without extra test-time inputs. Exchanging rolled-out future trajectories between clinically matched patients further confirms that these gains depend on patient-specific forward dynamics rather than generic diagnosis-level priors (\textbf{Extended Data Fig.~\ref{fig:rollout}d}). In this retrospective evaluation, the same frozen model supported multiple prediction and retrieval tasks. Prospective studies are needed to assess whether its predictions improve clinical decisions or hospital capacity planning.

Our study has several limitations. 
First, imaging studies and physiological monitoring currently enter the trajectory through clinical report text and discrete laboratory values rather than raw 3D volumes or continuous bedside waveforms; integrating volumetric imaging and waveform encoders into the event stream remains an important next step. 
Second, although frozen \methodname representations transferred reliably to the external cohort without backbone fine-tuning, event timing and order sequences reflect routine clinical workflows, so deployment in care settings with markedly different testing frequencies may benefit from lightweight local calibration. 
Third, \methodname models observational care dynamics rather than causal or counterfactual effects of alternative treatments. Comparing candidate interventions before administration will require extending this framework to action-conditioned rollouts, where candidate orders such as fluid resuscitation, vasopressor titration, antimicrobial escalation or surgery are supplied as explicit inputs. Extending latent state forecasting toward raw multimodal sensing and action-conditioned simulation offers a path from passive clinical risk scoring toward interactive decision support across the hospital stay.

\section{Methods}
\label{sec:methods}

\subsection{Data sources and study populations}

\paragraph{Study population}
The pretraining corpus comprised 1,492,639 patients and 2,091,870 inpatient stays. The evaluation set comprises 53,414 records from 38,809 stays among 37,074 patients (\textbf{Extended Data Table~\ref{tab:ed-benchmark-overview}}). The pretraining corpus, validation set and benchmark were mutually exclusive by patient.
Across the full source population, 52.0\% of patients were male and 48.0\% were female (\textbf{Extended Data Table~\ref{tab:ed-cohort-demographics}}). Admission department and length-of-stay distributions are reported in \textbf{Extended Data Tables~\ref{tab:ed-admission-departments} and \ref{tab:ed-length-of-stay-distribution}}, and entry counts by modality and subdomain are reported in \textbf{Extended Data Table~\ref{tab:ed-modality-distribution}}.

The internal cohort comprised 2,206,404 stays from 1,593,384 patients. 
Records covered medical and surgical stays and included admission notes, progress notes, imaging and examination reports, laboratory results, medications, procedures and discharge summaries. 
The external cohort comprised 12,603 stays from 10,626 patients.
Both the internal and external benchmark cohorts were excluded from pretraining at the patient level. The internal benchmark was drawn from the same data sources as the pretraining corpus, whereas the external benchmark was drawn from independent data sources not represented during pretraining.

\paragraph{Data governance, de-identification and ethical oversight}
All clinical records used for pretraining and evaluation were anonymized and de-identified prior to research access. 
Direct personal identifiers, including patient names, identification numbers, contact information and street addresses, were removed, original patient and admission identifiers were replaced with irreversible anonymized keys, and free-text clinical notes underwent automated de-identification to scrub personally identifiable information. 
All data processing, model pretraining and evaluation were conducted within a controlled, access-restricted and audited compliant computing environment enforcing role-based access, network isolation and strict prohibitions against re-identification or export of individual-level records. 
Because this work consisted solely of retrospective secondary analysis of fully de-identified clinical data with no patient contact and minimal risk to individuals, the requirements for individual informed consent and patient-level privacy authorization were waived under applicable ethical oversight and data-protection governance.

\subsection{Data preprocessing and concept normalization}

\paragraph{Record linkage}
Within each cohort and data source, we linked repeat stays by anonymized patient identifier and kept a separate record from admission to discharge for each hospital stay. Where structured records and clinical narratives were stored separately, we linked hospital stays to radiology reports and discharge summaries. We assigned intensive-care unit stays to their parent hospital stays and retained the original event timestamps.

\paragraph{Bilingual translation and quality control}
To support joint multilingual pretraining, Chinese-language inpatient records from the internal cohort were also translated into parallel English trajectories on a field-by-field basis while preserving patient identifiers, event timestamps and sequence order. Clinical narratives (admission notes, progress notes, examination reports, operative descriptions and discharge summaries) were translated in context while retaining numerical values, dosages, measurement units, negations and temporal relations, and recurring clinical entities were mapped through a shared category-specific terminology glossary; automated parity checks verified structural completeness and exact alignment of stay counts, timestamps and event tags across languages.

\paragraph{Standard clinical concepts}
Diagnoses, medications, laboratory tests, examination records, and procedures were mapped to standard concepts in the Observational Medical Outcomes Partnership (OMOP) Common Data Model\citep{reich2024ohdsi}. Across all sources, the normalized vocabulary encompasses 22,546 observed diagnostic concepts across 26 categories (15.6~million entries), 7,384 observed medication concepts across 17 categories (108.0~million entries), 8,585 observed laboratory concepts across 37 categories (618.8~million entries) and 14,641 observed procedural concepts across 19 categories (1.7~million entries), together with 164 standardized examination concepts across 18 examination types (10.4~million entries; \textbf{Fig.~\ref{fig:overview}c}).

\paragraph{Measurements and reports}
We retain numerical values, measurement units, reference intervals and abnormality flags for laboratory panels and individual analytes. Diagnostic imaging and bedside examinations enter the record as timestamped reports.

\subsection{Formulation of inpatient trajectories and clinical availability timestamps}

\paragraph{Event sequence and patient state}
We represent each inpatient stay as a time-ordered sequence of heterogeneous clinical events (\textbf{Fig.~\ref{fig:overview}b}), spanning patient and admission background (demographics, department, chief complaint and medical history), admission and discharge diagnoses, clinical observations (laboratory results, vital signs, imaging and examination reports, and progress notes) and interventions (medications and surgical or interventional procedures). At any clinical query time $t$ after admission, the visible patient history $\mathcal{H}_t$ consists of all recorded events whose clinical availability time $\tau_i$ precedes or equals $t$:
\begin{equation}
  \mathcal{H}_t=(e_i)_{i:\,\tau_i\leq t},
  \qquad e_i=(c_i,s_i,\tau_i),
  \qquad z_t=F_\theta(\mathcal{H}_t),
  \label{eq:history}
\end{equation}
where $c_i$ denotes the multimodal content of event $i$, $s_i$ is its recorded time in hours and $\tau_i$ is the time at which its content becomes clinically available. An event encoder maps each event $e_i$ into a shared embedding space, and the trajectory backbone $F_\theta$ integrates the sequence to produce the latent patient state $z_t \in \mathbb{R}^d$ at time $t$. Sequences contain only observed clinical events without fixed-interval time binning or empty-event placeholders, preserving irregular inter-event intervals through continuous timestamps.

\paragraph{Clinical availability timestamps}
Laboratory and imaging results enter $\mathcal{H}_t$ when the report is verified and released. Clinical notes enter when signed, and medications and procedures enter when administration or execution begins. We exclude discharge summaries, follow-up records and billing codes assigned at discharge from admission and inpatient prediction windows. Events within each stay follow recorded order.

\paragraph{Trajectory windows}
Pretraining uses windows of up to 256 event positions from a single stay in recorded order. Each later window retains the admission context and the last two clinical events of the preceding window. Admission context and repeated events provide history, and only newly included target events contribute to the loss.

\subsection{Evaluation tasks and protocols}

\paragraph{Benchmark design and leakage control}
We curated a multi-center inpatient benchmark spanning 10 task families in the internal and external cohorts (\textbf{Fig.~\ref{fig:overview}f--h} and \textbf{Extended Data Table~\ref{tab:ed-benchmark-overview}}), encompassing 606 tasks (588 supervised and 18 retrieval) and 1,067 cohort-by-task combinations (600 internal and 467 external). Across the nine supervised task families, the curated splits retain 146,653 records in training (66,618), validation (34,949) and test (45,086) sets, with patients assigned to one split per task (\textbf{Extended Data Table~\ref{tab:ed-benchmark-splits}}). For care-pathway retrieval, the five-fold evaluation includes 55,207 records, including 8,328 positive queries and 46,879 shared negative candidates. Together, the curated test sets and positive retrieval queries contribute 53,414 evaluation records from 37,074 unique patients, 38,809 distinct stays and 9,321,220 input events; including all splits and shared negative candidates, the full benchmark covers 201,860 records from 108,962 patients, 123,487 stays and 39,528,978 input events.

Each task is anchored to a clinically realistic decision time and restricts model inputs strictly to records from the index stay available before that cutoff: admission tasks use chief complaint, history of present illness, past medical history, physical examination, initial workup and preliminary admission diagnosis; 24-h tasks add all verified notes, laboratory results, imaging reports and treatment orders recorded within the first 24~h; preoperative tasks combine admission context with the 24~h preceding the target operation; and discharge tasks use the full stay up to discharge. To prevent temporal target leakage, discharge summaries, post-discharge follow-up records and discharge billing codes are excluded from all admission, 24-h and preoperative windows. In addition, we manually audited pre-cutoff clinical documentation across high-risk windows, particularly preoperative ward-round notes, surgical plans and preoperative discussions, removing records that explicitly disclosed planned operative grades or post-cutoff outcomes.

\paragraph{Comparator models}
Eight models served as comparators. The demographic baseline uses age and sex at admission\citep{tsui2023mortality}. Three structured EHR sequence models encoded chronological sequences of structured clinical events: EHRMamba\citep{fallahpour2025ehrmamba} was pretrained from scratch on the same pretraining corpus using structured event sequences, whereas CLMBR-T\citep{wornow2023ehrshot} and MOTOR-T\citep{steinberg2024motor} were evaluated directly using their publicly released pretrained weights on the structured clinical codes in the benchmark cohorts. Four text encoders were evaluated on clinical notes and structured event descriptions available by each task cutoff: PubMedBERT\citep{gu2022pubmedbert}, BCModernBERT\citep{sounack2025modernbert} (large checkpoint), GatorTron\citep{yang2022gatortron} (large checkpoint) and OpenAI embedding 3\citep{openai2024embedding} (text-embedding-3-large).

\paragraph{Evaluation protocol}
All pretrained representation models remained frozen throughout downstream evaluation. For each supervised task and data source, we fitted task-specific linear prediction models using the training split. Features were standardized using training-set statistics. We used $L_2$-regularized logistic regression for binary classification, independent logistic regression models for multi-label diagnosis prediction, multinomial logistic regression for laboratory abnormality grading, ridge regression for continuous length of stay and $L_2$-penalized Cox proportional hazards models for survival outcomes. Final performance was evaluated on patient-disjoint test sets. Main supervised evaluations used eight-step rollout-augmented \methodname representations, whereas zero-shot care-pathway retrieval ranked frozen full-stay representations by cosine similarity across five folds.

\paragraph{Discharge diagnosis prediction}
Early diagnostic phenotyping helps narrow the differential before full workups return. We formulated discharge diagnosis prediction as multi-label classification predicting eligible diagnoses confirmed at discharge that had not appeared in prior stays, while permitting preliminary admission impressions in the input. The two input windows end at admission (0~h) and 24~h after admission and use the same stays across 280 distinct diagnoses in the internal cohort and 216 in the external cohort (283 unique diagnoses across cohorts; \textbf{Fig.~\ref{fig:early}a,b} and \textbf{Extended Data Table~\ref{tab:ed-benchmark-splits}}). Split counts include stays with at least one eligible diagnosis. For each label, we scored all valid test stays from eligible sources, including those with no positive labels. In both the main analyses and ablations, we averaged each metric first across synonymous labels for each diagnosis and then across diagnoses within each cohort. Cross-cohort summaries gave the two cohorts equal weight.

\paragraph{Laboratory abnormality grading}
Anticipating imminent laboratory derangements ahead of blood draws helps trigger earlier electrolyte or hematologic correction. We constructed four-class ordinal severity tasks (normal, mild, moderate and severe; grades 0--3) for five routine blood assays: hemoglobin (anemia), potassium (hyperkalemia), glucose (hypoglycemia), sodium (hyponatremia) and platelet count (thrombocytopenia), using prespecified clinical severity thresholds (\textbf{Extended Data Table~\ref{tab:ed-lab-grade-thresholds}}). For every sample, the input trajectory is truncated strictly before the target measurement timestamp so that the target value and all subsequent records are withheld. The five assays contributed 26,545 records overall, including 8,421 test records (\textbf{Extended Data Table~\ref{tab:ed-benchmark-splits}}). Performance is reported as macro-AUROC and macro-F1 per assay.

\paragraph{AKI and sepsis prediction}
Flagging incipient organ injury or sepsis early creates a window for preventive care before overt decompensation. Using admission records and clinical events from the first 24~h, we formulated separate binary tasks predicting subsequent inpatient onset of acute kidney injury (AKI, defined by KDIGO creatinine and renal-function criteria\citep{kdigo2012aki} with verified onset timestamps) and sepsis (defined by Sepsis-3 criteria\citep{singer2016third}) occurring after 24~h. The two endpoints comprised 14,972 records overall, including 3,914 test records (\textbf{Extended Data Table~\ref{tab:ed-benchmark-splits}}). Performance is reported as AUROC and AUPRC for each endpoint.

\paragraph{Surgical grade prediction}
Predicting surgical grade before surgery can inform planning for anesthesia and postoperative intensive care. For surgical stays in the internal and external cohorts, we formulated a binary task distinguishing higher-grade operations (grades 3--4, covering 135 distinct procedures such as coronary artery bypass grafting, craniotomy for hematoma evacuation and frozen elephant trunk stent implantation; 338 cases) from lower-grade procedures (grades 1--2, covering 214 procedures such as abscess incision and drainage or superficial biopsy; 604 cases) across 349 unique procedure names. Inputs combine admission context with clinical records from the 24~h preceding the target operation (or from admission to surgery when the interval is under 24~h), excluding the operation and all later records. Pre-cutoff documentation, including ward-round notes, surgical plans and preoperative discussions, was manually audited case by case to remove any explicit mention of planned operative grades or target procedures. The task comprised 942 records, including 280 test records (\textbf{Extended Data Table~\ref{tab:ed-benchmark-splits}}). Performance is reported as AUROC and AUPRC.

\paragraph{In-hospital mortality prediction}
Early mortality risk stratification helps prioritize monitoring for critically ill admissions. Using admission records and the first 24~h of care, this binary task predicts death before discharge from the index stay in the internal cohort. The task comprised 2,553 records (600 in-hospital deaths and 1,953 live discharges; 850 test records; \textbf{Extended Data Table~\ref{tab:ed-benchmark-splits}}). Performance is reported as AUROC and AUPRC.

\paragraph{Prolonged hospital stay prediction}
Early identification of prolonged hospital stays informs bed-capacity planning, discharge coordination and DRG cost management. Using admission records and the first 24~h of care, this binary task predicts whether total length of stay exceeds seven days in the internal and external cohorts. The task comprised 2,946 records, including 984 test records (\textbf{Extended Data Table~\ref{tab:ed-benchmark-splits}}). For the dynamic analysis, the same 728 stays lasting more than 72~h contributed one test record at each of 24, 48 and 72~h, with 677 internal and 51 external records per time point. We evaluated the same frozen \methodname model at all three time points (\textbf{Fig.~\ref{fig:operations}b}). Performance is reported as AUROC and AUPRC.

\paragraph{Length of stay prediction}
Estimating length of stay in days complements binary prediction of prolonged hospital stays for ward scheduling. From the same first-24-h observation window, this continuous regression task estimates total length of stay in days (including fractional days; median 3.40~days, interquartile range 2.05--6.06~days) in the internal cohort. The task comprised 507 records, including 124 test records (\textbf{Extended Data Table~\ref{tab:ed-benchmark-splits}}). Performance is reported as mean absolute error (MAE) in days and $R^2$.

\paragraph{30-day readmission prediction}
Spotting patients with residual instability at discharge helps focus transitional care and early outpatient follow-up. Using the complete index stay record up to and including discharge documentation, this binary task predicts hospital readmission within 30~days in the internal and external cohorts. The task comprised 4,542 records (837 positive 30-day readmissions; 1,503 test records; \textbf{Extended Data Table~\ref{tab:ed-benchmark-splits}}). Performance is reported as AUROC and AUPRC.

\paragraph{Post-discharge event prediction}
Estimating 1-year risk of major post-discharge events supports preventive follow-up and trial endpoint enrichment. Using the completed stay record up to discharge, we formulated right-censored time-to-event analysis for the first recorded post-discharge event within one year across ten major endpoints: acute kidney injury, acute myocardial infarction, acute respiratory failure, acute stroke, cardiac arrest, deep vein thrombosis, gastrointestinal bleeding, pneumonia, pulmonary embolism and sepsis. Each record pairs an event indicator with follow-up duration in days from discharge to first onset or censoring. The benchmark comprises 50,190 records across the ten endpoints, including 15,920 test records (\textbf{Extended Data Table~\ref{tab:ed-benchmark-splits}}), with individual stays eligible to contribute across endpoints. Performance is reported as endpoint-specific and macro-averaged concordance index ($C$-index).

\paragraph{Care-pathway retrieval}
Retrieving phenotypically matched stays aids trial eligibility pre-screening, comparator cohort matching and historical case lookup beyond coarse diagnostic codes. Given a completed stay up to discharge, models rank candidate stays from the same data source by cosine similarity to identify those sharing the same prespecified care pathway. Each of the 18 pathways is defined at the stay level by a target diagnosis paired with its first-line medication and/or therapeutic procedure (six disease--medication--procedure, five disease--medication and seven disease--procedure pathways; \textbf{Extended Data Table~\ref{tab:ed-care-pathway-definitions}}). Candidate stays were screened by rule-based criteria and verified against clinical records to confirm treatment--disease linkage and clinical chronology. Five-fold evaluation uses 8,328 positive queries (6,991 in the internal cohort across 18 pathways and 1,337 in the external cohort across 15 pathways; \textbf{Extended Data Table~\ref{tab:ed-benchmark-splits}}). In each round, positive cases in one fold serve as queries. The other four folds and the shared negatives from the same source form the candidate pool. Across sources, the evaluated queries and 46,879 shared negatives total 55,207 records. Performance is reported as macro-averaged $\mathrm{Hit}@10$ and $\mathrm{nDCG}@20$.

We further evaluated two clinically realistic retrieval regimes across five representative diseases (osteoporosis, coronary heart disease, uterine fibroids, hypertension and chronic gastritis). First, in early 24-h care-pathway retrieval (\textbf{Fig.~\ref{fig:stratification}c}), queries used only admission background and clinically available records within the first 24~h of hospitalization ($N=2{,}211$ queries across the five diseases: 1,422 hypertension, 453 coronary heart disease, 177 osteoporosis, 91 chronic gastritis and 68 uterine fibroids, restricted to stays with at least two-thirds of prespecified cohort features documented by 24~h). Each query was ranked by cosine similarity against same-source stays from other patients that had already been discharged prior to the query admission (combining other cross-validation folds of the target pathway with the same-source negative pool, requiring at least 15 eligible historical candidates), with overall performance summarized by the mean per-query $\mathrm{nDCG}@20$ across the five diseases. Second, in free-text cohort retrieval (\textbf{Fig.~\ref{fig:stratification}d}), we used a description of each disease cohort's inclusion and exclusion criteria as the query. A stay counted as positive if it met those criteria, even if it fell outside the prespecified care pathway for that disease. We ranked completed stays by cosine similarity to the query and evaluated the ranking using $\mathrm{nDCG}@20$.

\subsection{Model architecture}
\methodname couples an online event encoder $E_\phi$ with a causal predictor $G_\psi$ that forecasts subsequent event timing and latent representations against a target encoder (\textbf{Fig.~\ref{fig:overview}d,e}).

\paragraph{Event encoding}
For a text event, the online encoder $E_\phi$ extracts the representation of the last token from a pretrained multilingual text backbone, Qwen3-Embedding-8B\citep{zhang2025qwen3embed}. The base weights are tuned with low-rank adaptation (LoRA)\citep{hu2022lora} applied to the query, key, value and output attention projections (rank 16, $\alpha=32$, dropout 0.05). For sex, age, admission department and discharge department, the encoder sums a learned field embedding and a learned value embedding of the same dimension, with admission and discharge departments sharing value embeddings while retaining distinct field embeddings. 
A synthetic example of the formatted event sequence is shown in \textbf{Extended Data Box~\hyperlink{box:event-encoding}{1}}.

\paragraph{Causal history encoder}
Let $x_i=E_\phi(c_i) \in \mathbb{R}^{4,096}$ denote the content embedding of event $i$. Within each window, we express time relative to the first event and compress long intervals using $g(d)=\log(1+d)$. The predictor represents the history through event $i$ as
\begin{equation}
  u_j=P(x_j)+p_j+A\!\left(g(s_j-s_0)\right), \qquad
  h_i=\bigl[G_\psi(u_0,\ldots,u_i)\bigr]_i .
  \label{eq:event-history}
\end{equation}
Here the shared linear projection $P$ maps each 4,096-dimensional event vector into the 1,024-dimensional hidden space of the causal predictor, $p_j$ is a learned position embedding and $A$ embeds the relative time. The causal Transformer $G_\psi$ has six layers, eight attention heads, a hidden dimension of 1,024 and a feed-forward dimension of 4,096, with dropout of 0.05 on attention and feed-forward sublayers. Causal masking restricts each event to attend to itself and earlier positions in recorded order, including events recorded in the same hour.

\paragraph{Joint prediction of event timing and content}
Given the 1,024-dimensional hidden state $h_i$, because expected clinical events depend on elapsed time, \methodname first estimates the interval to the next recorded event and uses that estimate to predict its content embedding. Let $\widehat q_{i+1}$ denote the interval on the transformed time scale and $\widehat s_{i+1}$ the event time in hours. The predictions are
\begin{equation}
  \begin{aligned}
    \widehat q_{i+1} &= T\!\left(\operatorname{LayerNorm}(h_i)\right),\\
    \widehat x_{i+1} &= O\!\left(h_i+Q(\widehat q_{i+1})\right),\\
    \widehat s_{i+1} &= s_i+g^{-1}(\widehat q_{i+1}).
  \end{aligned}
  \label{eq:jepa}
\end{equation}
The time head $T$ produces a scalar, $Q$ maps it into this hidden space and the linear output projection $O$ returns a 4,096-dimensional event embedding. Each of $A$, $T$ and $Q$ has one hidden layer of width 32 with a GELU activation. During autoregressive rollout, the model appends $(\widehat x_{i+1},\widehat s_{i+1})$ to the history and repeats equations~\eqref{eq:event-history} and~\eqref{eq:jepa}. Starting from the last observed event, the predicted intervals determine how much clinical time the rollout spans. For downstream tasks at a clinical cutoff, mean-pooling the embeddings of observed history events yields the history representation ($H \in \mathbb{R}^{4,096}$), while mean-pooling the embeddings of $k$ rolled-out future events yields the future representation ($F \in \mathbb{R}^{4,096}$), concatenated with $H$ as $[H,F] \in \mathbb{R}^{8,192}$.

\subsection{Self-supervised pretraining and implementation}

\paragraph{Content and time targets}
For each target event $j$, supervision combines its stop-gradient target content embedding $y_j$ with its log-compressed waiting time $q_j=\log(1+\Delta s_j)$. To prevent concurrent events recorded at identical timestamps ($\Delta s_j=0$) from dominating temporal regression, strictly positive waiting times receive double weight via $w_j=1+\mathbf{1}_{\{\Delta s_j>0\}}$. For a set $\mathcal S$ of valid predictions, the joint loss is
\begin{equation}
  \mathcal L(\mathcal S)=
  \frac{1}{|\mathcal S|}\sum_{j\in\mathcal S}\|\widehat x_j-y_j\|_1
  +\lambda_t
  \frac{\sum_{j\in\mathcal S}w_j\,\ell(\widehat q_j-q_j)}
       {\sum_{j\in\mathcal S}w_j},
  \label{eq:joint-loss}
\end{equation}
where the $L_1$ norm sums absolute errors across the 4,096 embedding dimensions, $\ell$ is the smooth $L_1$ loss with transition at unit absolute error and $\lambda_t=1{,}024$ balances the scale of scalar interval regression against high-dimensional content prediction. Because $\widehat q_j$ also enters the content prediction (equation~\eqref{eq:jepa}), both terms train the time head.

\paragraph{Next-event and rollout training objectives}
We apply this loss to every eligible next event following an observed history ($\mathcal S_{\mathrm{next}}$) and to a rollout over two consecutive events following a sampled history ($\mathcal S_{\mathrm{rollout}}$). The training objective is
\begin{equation}
  \mathcal L_{\mathrm{train}}=
  \mathcal L(\mathcal S_{\mathrm{next}})+\mathcal L(\mathcal S_{\mathrm{rollout}}).
  \label{eq:rollout}
\end{equation}
In each window we sample uniformly among positions followed by two eligible targets. A window without such a pair contributes only to the next-event term.

\paragraph{Training stages and checkpoint selection}
We adapt the staged training strategy\citep{yang2026clinjepa} with modifications for irregular multimodal event sequences and joint interval-and-content supervision: warming up the sequence predictor, aligning event semantics without representation collapse, and mitigating multi-step rollout drift. 
First (15\% of steps), to prevent gradients from a randomly initialized predictor from perturbing pretrained text representations, we train the predictor with the event encoder frozen, feeding the first predicted embedding and time back into the history for the second prediction.
Second (40\%), to adapt event embeddings to clinical trajectory dynamics while maintaining stable targets, we jointly train the predictor, online LoRA adapters and categorical embeddings using an exponential moving average (EMA) of the online encoder parameters as the target encoder. 
Third (15\%), we freeze the online encoder while continuing to update the predictor and target moving average so the predictor converges as the representation space stabilizes; both middle phases condition the second prediction on the observed intermediate event and time. 
Finally (30\%), we resume rollout training of the predictor to align training with test-time multi-step rollout. We select the final-phase checkpoint with the lowest validation $L_1$ error for next-event content prediction.

\paragraph{Implementation details and computing environment}
The full-scale model was trained for one epoch with an effective global batch size of 256. Optimization used AdamW ($\text{weight decay}=0.01$) with separate learning-rate groups ($5\times 10^{-5}$ for online LoRA and categorical embeddings; $5\times 10^{-4}$ for the causal predictor and prediction heads), linear warmup over the first 3\% of steps followed by cosine decay, and separate gradient-norm clipping at 1.0 for the encoder and predictor. Distributed data-parallel pretraining used padding-free sequence packing, gradient checkpointing and \texttt{bfloat16} mixed precision with FlashAttention-3 across 32 GPUs (four 8-GPU nodes) in Python~3.12 and PyTorch~2.9.1 (Transformers~4.57.6 and PEFT~0.18.1). Classification and regression models were implemented using \texttt{scikit-learn}. Penalized Cox models were fitted using SciPy with the Breslow method for handling tied event times. Manifold projections used \texttt{umap-learn} (v0.6.0).

\subsection{Embedding space and trajectory visualization}

For event-level visualization, we projected $L_2$-normalized online event embeddings into two dimensions using 50-component principal component analysis followed by UMAP\citep{mcinnes2018umap} (\textbf{Fig.~\ref{fig:repr}a--e}), and measured category agreement among the 15 nearest neighbors by cosine similarity in the original event space. For stay-level visualization, we separately applied 50-component principal component analysis and UMAP to the causal predictor's discharge hidden states (\textbf{Fig.~\ref{fig:repr}f}), and linked each patient's successive stays chronologically on this reference map (\textbf{Fig.~\ref{fig:repr}g,h}).

For held-out stays, we compared eight-step rollouts with observed trajectories after a pre-discharge cutoff (\textbf{Extended Data Fig.~\ref{fig:ed-rollout-traj}a--c}). From discharge records, we defined recovery as documented clinical improvement and deterioration as clinical worsening, critical decompensation or adverse discharge. We fitted outcome and phenotype axes by $L_2$-regularized logistic regression on moving averages of patient states to separate deterioration from recovery and cardiopulmonary from systemic presentation. Linear discriminant analysis separated state changes across four primary diagnosis groups: pulmonary, cardiovascular, digestive and malignancy. Both projections used five-fold cross-validation grouped by patient. We measured cosine similarity between predicted and observed states and their changes in the original space, using other patients' trajectories as controls.

\subsection{Ablation studies}

We conducted controlled ablation experiments to isolate the effects of the self-supervised pretraining paradigm, pretraining corpus scale and composition, test-time rollout horizon, patient-specific rollout dynamics and event-interval supervision (\textbf{Extended Data Tables~\ref{tab:ed-rollout-steps}--\ref{tab:ed-pretraining-data-scaling}}).

\paragraph{Training paradigm}
To guide the choice of pretraining paradigm for \methodname, we empirically compared a joint-embedding predictive architecture (JEPA) against three alternative embedding-level sequence objectives under matched pretrained event encoders, sequence model capacity and optimization schedules (\textbf{Extended Data Table~\ref{tab:ed-training-paradigm}}): masked event prediction (MEP), next-event prediction (NEP) and their combination (MEP+NEP). Each model was evaluated on identical downstream splits alongside \methodname.
All three baselines operated on the same multimodal patient sequences, integrating clinical narratives with structured information.

In MEP, approximately 70\% of event positions were randomly masked and reconstructed from bidirectional context. All masked targets were supervised with embedding-level mean squared error (MSE) against frozen event embeddings for clinical text, code embeddings for medical code and categorical embeddings for age, sex and department.
In NEP, unmasked sequences were used to predict the next time block under block-causal attention, allowing bidirectional interaction within the current block while excluding future blocks. Text events in the target block were summarized by their mean embedding and supervised with mean squared error. Medical codes were predicted over full type-specific vocabularies with multi-label sigmoid binary cross-entropy, using codes present in the target block as positives and computing the loss only for code types represented in that block. Age, sex and department targets were likewise supervised with embedding mean squared error.
For understanding of both a patient's overall clinical state and how that state evolves over time, MEP+NEP trained a shared backbone under equally weighted masked-reconstruction and next-block prediction objectives.
Across the two cohorts, forward next-block prediction (NEP, overall index 0.7543) exceeded masked reconstruction (MEP, 0.7496) and their combination (MEP+NEP, 0.7497). Relative to these non-JEPA baselines, \methodname achieved stronger overall downstream transfer. Although JEPA did not dominate on every task, its stronger observed-history transfer and support for multi-step latent rollout motivated adopting JEPA for \methodname.

\paragraph{Pretraining data scaling}\label{sec:pretraining-data-scaling}
To assess how pretraining volume, bilingual alignment and multi-center diversity affect downstream transferability, we trained five configurations (S1--S5) under the content-prediction objective ($\lambda_t=0$) spanning 1.2--82.8~billion pretraining tokens (\textbf{Extended Data Table~\ref{tab:ed-pretraining-data-scaling}}). S1 and S2 used 10\% (1.2B tokens) and 50\% (6.2B tokens) of the records within the internal cohort, respectively; S3 (12.1B tokens) added the parallel English trajectories of S2; S4 (22.7B tokens) added English-language records from another source; and S5 (82.8B tokens) used the full pretraining corpus. All scaling configurations were evaluated using frozen representations of the observed history ($k=0$).

\paragraph{Inference rollout depth and matched-patient future exchange}\label{sec:rollout-depth-ablation}
To quantify how latent trajectory extrapolation contributes to downstream prognosis, we evaluated frozen representations from the full-scale \methodname checkpoint across test-time rollout horizons $k \in \{0, 2, 4, 8, 16\}$ at identical task cutoffs, comparing history-only representations ($k=0$, $H \in \mathbb{R}^{4,096}$) against rollout-augmented representations ($k \ge 2$, $[H,F] \in \mathbb{R}^{8,192}$) in the internal and external cohorts (\textbf{Extended Data Fig.~\ref{fig:rollout}a,b} and \textbf{Extended Data Table~\ref{tab:ed-rollout-steps}}). To test whether rolled-out future vectors capture patient-specific dynamics rather than shared diagnosis- or department-level priors, we further performed a counterfactual future-exchange experiment on prolonged hospital stay prediction, 30-day readmission prediction and laboratory abnormality grading (\textbf{Extended Data Fig.~\ref{fig:rollout}c,d}): test stays from the same data source were strictly matched on admission diagnosis, clinical department, age group and sex, and each patient's observed history $H_i$ was paired with the rolled-out future $F_j$ ($k=8$) of their matched peer $[H_i, F_j]$ under the fixed downstream model trained on $[H,F]$, comparing predictions against the patient's own ground-truth outcome via 2,000 matched-pair bootstrap resamples.

\paragraph{Event-time prediction}\label{sec:event-time-ablation}
To isolate the contribution of joint event-interval supervision before test-time rollout, we compared the full-corpus content-only configuration S5 ($\lambda_t=0$ in equation~\eqref{eq:joint-loss}) against S5\textsubscript{time} ($\lambda_t=1{,}024$), which trained the time head jointly on next-event and rollout targets via equations~\eqref{eq:joint-loss} and~\eqref{eq:rollout} under the identical 82.8-billion-token corpus, architecture and four-stage curriculum, evaluating both checkpoints in history-only mode ($k=0$; \textbf{Extended Data Table~\ref{tab:ed-pretraining-data-scaling}}).

\subsection{Statistical analysis}
\label{sec:statistical-analysis}

Each supervised task was evaluated on a patient-disjoint test set. Care-pathway retrieval was evaluated across five folds. For the main benchmark tasks (\textbf{Figs.~\ref{fig:early}--\ref{fig:stratification}}, \textbf{Extended Data Fig.~\ref{fig:rollout}b} and \textbf{Extended Data Tables~\ref{tab:ed-primary-baseline}--\ref{tab:ed-retrieval-external}}), standard deviations and 95\% confidence intervals were estimated using 10,000 patient-level bootstrap resamples of test predictions, unless otherwise specified below. Pairwise comparisons between \methodname and primary comparators (OpenAI embedding 3 and EHRMamba) used two-sided paired patient-level bootstrap tests, with significance thresholds indicated at $P<0.05$, $P<0.01$ and $P<0.001$.

For dynamic prediction of prolonged hospital stays across 24~h, 48~h and 72~h (\textbf{Fig.~\ref{fig:operations}b}), rollout-horizon ablations (\textbf{Extended Data Fig.~\ref{fig:rollout}a} and \textbf{Extended Data Table~\ref{tab:ed-rollout-steps}}) and pretraining ablations (\textbf{Extended Data Tables~\ref{tab:ed-training-paradigm} and \ref{tab:ed-pretraining-data-scaling}}), uncertainty estimates and two-sided paired tests were obtained from 2,000 patient-level bootstrap resamples. For the counterfactual future-exchange analysis (\textbf{Extended Data Fig.~\ref{fig:rollout}d}), 2,000 pair-level bootstrap resamples were drawn over matched patient pairs to compute AUROC distributions, 95\% confidence intervals and two-sided paired bootstrap $P$ values. Where performance was summarized across the internal and external cohorts, each cohort with an available estimate received equal weight.

In the additional cohort-screening evaluations, early 24-h care-pathway retrieval (\textbf{Fig.~\ref{fig:stratification}c}) computed 95\% confidence intervals from 10,000 patient-level bootstrap resamples and evaluated pairwise differences in per-query $\mathrm{nDCG}@20$ using two-sided paired $t$-tests. The overall comparison of $\mathrm{nDCG}@20$ across the five representative diseases in free-text eligibility-criteria retrieval (\textbf{Fig.~\ref{fig:stratification}d}) used a one-sided exact paired sign test, and per-disease comparisons used one-sided paired candidate-level bootstrap resampling. We report $P$ values for both retrieval analyses. In latent trajectory geometry analyses (\textbf{Extended Data Fig.~\ref{fig:ed-rollout-traj}a--c}), window-level concordance between observed and rolled-out shift axes was quantified with Pearson's correlation coefficient ($r$), and step-wise cosine similarities across validation windows were summarized as mean $\pm$ s.d.

\newpage

\section*{Contributions}
\phantomsection\label{sec:contributions}
Core Contributors and Contributors are listed alphabetically by given name.

\begingroup
\raggedright
\makeatletter
\newcommand{\listedauthor}[2]{%
  \protected@write\@auxout{}{\string\author{#1}}%
  \mbox{#1\ant@sup{#2}}}
\makeatother

\subsection*{Core Contributors}
\listedauthor{Chenglong Ma}{1,2,3},
\listedauthor{Guangkun Nie}{1,4},
\listedauthor{Minghao Wu}{1,5},
\listedauthor{Xiangchen Cheng}{1,6},
\listedauthor{Xingyu Fan}{1,7},
\listedauthor{Yakun Zhu}{1,3},
\listedauthor{Yujie Xiao}{1,4}

\subsection*{Contributors}
\listedauthor{Anqi Cui}{1},
\listedauthor{Bo Wang}{8},
\listedauthor{Dan Yang}{1},
\listedauthor{Danfeng Yu}{9},
\listedauthor{Fanrui Zhang}{1,3},
\listedauthor{Feng Qiu}{1},
\listedauthor{Fuyu Bai}{1},
\listedauthor{Gang Li}{1},
\listedauthor{Guangpeng Yin}{10},
\listedauthor{Hongming Shan}{2},
\listedauthor{Huanze Tang}{1},
\listedauthor{Jian Wang}{1},
\listedauthor{Jiaqi Zhang}{1},
\listedauthor{Jiaxing Lin}{1},
\listedauthor{Jiyao Liu}{1},
\listedauthor{Juncheng Yang}{1},
\listedauthor{Junyang Wu}{1},
\listedauthor{Meirui Jiang}{1},
\listedauthor{Meng Zhou}{1},
\listedauthor{Peng Yi}{1},
\listedauthor{Qiang Zhou}{1},
\listedauthor{Rongbin Li}{1},
\listedauthor{Sihan Ding}{1},
\listedauthor{Sihan Wang}{1},
\listedauthor{Sijia Peng}{1},
\listedauthor{Siyuan Chen}{1,3},
\listedauthor{Songlin Lv}{1},
\listedauthor{Tu Hong}{11},
\listedauthor{Wenhan Wang}{1,3},
\listedauthor{Wenjie Li}{1,3},
\listedauthor{Wenyi Fu}{1},
\listedauthor{Xiaoyan Yang}{1},
\listedauthor{Xinyan Deng}{1},
\listedauthor{Xinyuan Zhu}{1,12},
\listedauthor{Yifan Zhou}{1},
\listedauthor{Yongchao Liu}{1},
\listedauthor{Yu Lin}{1},
\listedauthor{Yuandong Pu}{1},
\listedauthor{Yue Shen}{1},
\listedauthor{Yue Wang}{13},
\listedauthor{Yujie Zhang}{1,3},
\listedauthor{Yuliang Du}{1},
\listedauthor{Zhan Qiu}{1},
\listedauthor{Zhijie Bao}{1,3},
\listedauthor{Zilin Lu}{1}

\subsection*{Corresponding Authors}
\listedauthor{Yuanfeng Ji}{1},
\listedauthor{Junjun He}{1,3},
\listedauthor{Jinjie Gu}{1}

\subsection*{Affiliations}
\textsuperscript{1}Ant Group\par
\textsuperscript{2}Fudan University\par
\textsuperscript{3}Shanghai Innovation Institute\par
\textsuperscript{4}Peking University\par
\textsuperscript{5}The Chinese University of Hong Kong, Shenzhen\par
\textsuperscript{6}Shanghai Jiao Tong University\par
\textsuperscript{7}The Chinese University of Hong Kong\par
\textsuperscript{8}Xinhua Hospital, Shanghai Jiao Tong University School of Medicine\par
\textsuperscript{9}Nanjing Drum Tower Hospital, Chinese Academy of Medical Sciences \& Peking Union Medical College\par
\textsuperscript{10}Shanghai Ninth People's Hospital, Shanghai Jiao Tong University School of Medicine\par
\textsuperscript{11}The First Affiliated Hospital, Zhejiang University School of Medicine\par
\textsuperscript{12}Zhejiang University\par
\textsuperscript{13}Ruijin Hospital, Shanghai Jiao Tong University School of Medicine\par

\subsection*{Contact Information}
Chenglong Ma (\email{mcl546087@antgroup.com}) and Yuanfeng Ji (\email{jiyuanfeng.jyf@antgroup.com})

\endgroup

\newpage
\renewcommand{\bibfont}{\small}
\bibliographystyle{unsrtnat}
\bibliography{resource/bib/references}

\newpage
\par\noindent\begin{minipage}{\linewidth}
\section*{Extended Data Figures}
\centering
\captionsetup{type=edfigure}
  \includegraphics[width=\linewidth]{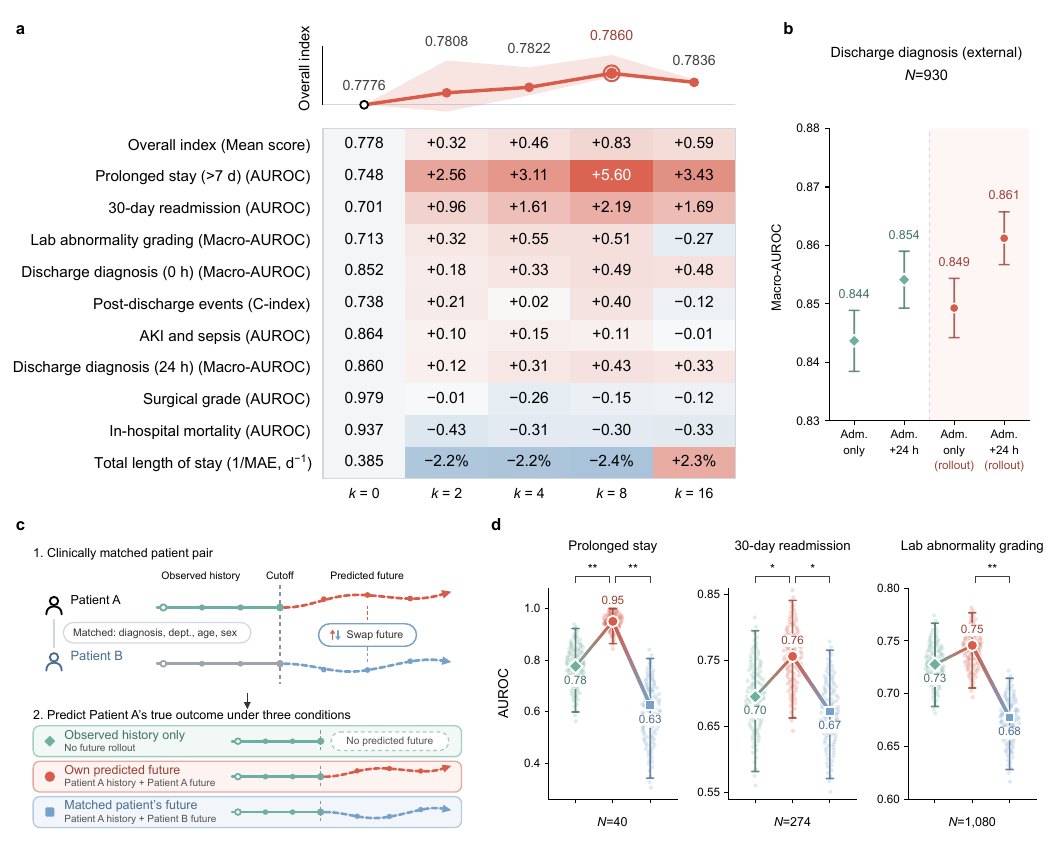}
  \caption{Prognostic contribution and patient specificity of latent future rollout. \textbf{a}, Rollout-horizon analysis across $k=0, 2, 4, 8$ and $16$ predicted future events (\textbf{Extended Data Table~\ref{tab:ed-rollout-steps}}). Top, change from $k=0$ in the overall index (line, mean change across ten measures; shading, range of cohort-specific changes). Labels show absolute index values, with the peak at $k=8$ circled. Bottom: baseline performance at $k=0$ and signed changes relative to $k=0$ (percentage points for AUROC and $C$-index; relative percentage for $1/\mathrm{MAE}$) across the overall index and all ten supervised benchmark measures. \textbf{b}, Effect of clinical context window (admission background only versus admission background plus the first 24~h of clinical events) and latent rollout ($k=8$) on discharge diagnosis macro-AUROC in the external cohort ($N=930$ test records per window with at least one of the 216 eligible diagnoses; diamonds and circles show means without and with latent rollout, respectively, and error bars indicate $\pm$~s.d. from 10,000 patient-level bootstrap resamples). \textbf{c}, Design of the matched-patient future-swap experiment. Patients matched on admission diagnosis, department, age group and sex exchange their predicted future representations while keeping each patient's observed history and true outcome fixed under the same downstream model. \textbf{d}, Pooled matched-patient future-swap performance for prolonged hospital stay ($N=40$ records, 20 pairs), 30-day readmission ($N=274$, 137 pairs) and laboratory abnormality grading ($N=1{,}080$ assay records, 540 pairs). Points and error bars show AUROC and 95\% confidence intervals from pair-level bootstrap resamples, background clouds show bootstrap distributions and brackets mark two-sided paired bootstrap comparisons ($^{*}P<0.05$, $^{**}P<0.01$).}
  \label{fig:rollout}
\end{minipage}
\clearpage

\par\noindent\begin{minipage}{\linewidth}
\centering
\captionsetup{type=edfigure}
  \includegraphics[width=\linewidth]{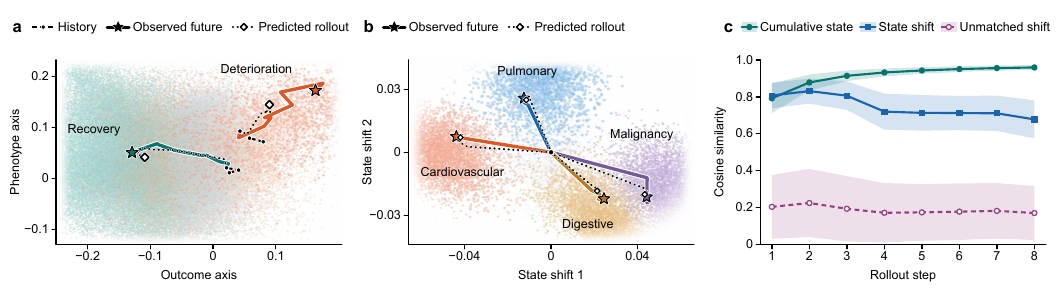}
  \caption{Eight-step latent state rollout from a clinical cutoff. \textbf{a}, Representative recovery (teal) and deterioration (orange) stays overlaid on reference stay states along the outcome and phenotype axes (dashed line, observed history; solid line with star, observed future; dotted line with diamond, predicted rollout). \textbf{b}, Mean four-disease state shifts from the cutoff at the origin overlaid on reference group shifts ($N=830$ stays; solid lines with stars, observed future; dotted lines with diamonds, predicted rollout). \textbf{c}, Step-wise cosine similarity across rollout steps comparing cumulative future state (teal), step-wise state shift (blue) and unmatched-patient shift controls (dashed magenta; $N=1{,}171$ windows; lines and shading show mean $\pm$ s.d.).}
  \label{fig:ed-rollout-traj}
\end{minipage}
\clearpage

\section*{Extended Data Tables}
\label{sec:extended-data}
\subsection*{Cohorts and benchmark design}

\begin{edpanel}
\edheading{tab:ed-benchmark-overview}{Benchmark application domains, clinical task families and evaluation scope}
\edcompact
\begin{tabularx}{\linewidth}{@{}>{\raggedright\arraybackslash}p{26mm}>{\raggedright\arraybackslash}p{29mm}>{\raggedright\arraybackslash}X r r r r@{}}
\toprule
 & & & \multicolumn{3}{c}{\textbf{Tasks}} & \\
\cmidrule(lr){4-6}
\textbf{Application domain} & \textbf{Task family} & \textbf{Clinical objective and input window} & \textbf{All} & \textbf{Internal} & \textbf{External} & \shortstack[r]{\textbf{Records}\\\textbf{(test or query / total)}} \\
\midrule
\multirow{4}{26mm}{Patient phenotyping and laboratory assessment}
  & Discharge diagnosis prediction
  & Multi-label prediction of newly confirmed discharge diagnoses from admission background (0~h) and first 24~h records (280 distinct diagnoses in the internal cohort and 216 in the external cohort; 283 unique diagnoses across cohorts).
  & 566 & 560 & 432 & 13,090 / 43,456 \\ \cmidrule(lr){2-7}
  & Laboratory abnormality grading
  & Prediction of abnormality severity (normal to severe) on a four-point scale for five blood tests using records available before each blood draw.
  & 5 & 5 & 5 & 8,421 / 26,545 \\
\midrule
\multirow{3}{26mm}{Acute and perioperative assessment}
  & AKI and sepsis prediction
  & Separate binary predictions of acute kidney injury (AKI, KDIGO) and sepsis (Sepsis-3) after 24~h using the first 24~h of records.
  & 2 & 2 & 2 & 3,914 / 14,972 \\ \cmidrule(lr){2-7}
  & Surgical grade prediction
  & Binary classification of higher-grade (grades 3--4) versus lower-grade (grades 1--2) surgery from admission and preoperative 24~h records.
  & 1 & 1 & 1 & 280 / 942 \\ \cmidrule(lr){2-7}
  & In-hospital mortality prediction
  & Binary screening for death before discharge from admission and first 24~h records.
  & 1 & 1 & \edmissing & 850 / 2,553 \\
\midrule
\multirow{4}{26mm}{Length of stay and post-discharge outcomes}
  & Prolonged hospital stay prediction
  & Binary prediction of a length of stay exceeding 7~days from admission and first 24~h records.
  & 1 & 1 & 1 & 984 / 2,946 \\
\bottomrule
\end{tabularx}
\par\smallskip
\textsuperscript{a}Positive retrieval queries evaluated across five folds. \textsuperscript{b}Includes 46,879 shared negative candidates (40,872 internal and 6,007 external). \textsuperscript{c}Comprises 45,086 supervised test records plus 8,328 positive retrieval queries (37,074 patients, 38,809 stays), and 201,860 records overall across 108,962 patients and 123,487 stays.
\end{edpanel}

\begin{edpanel}
\edheading{tab:ed-cohort-demographics}{Cohort demographics}
\centering
\begin{tabular*}{\linewidth}{@{\extracolsep{\fill}}llrr@{}}
\toprule
\textbf{Characteristic} & \textbf{Category} & \textbf{Patients, $N$} & \textbf{Percent (\%)} \\
\midrule
\multirow{2}{*}{Cohort} & Internal & 1,593,384 & 99.34 \\
 & External & 10,626 & 0.66 \\
\midrule
\multirow{3}{*}{Sex} & Male & 833,898 & 51.99 \\
 & Female & 769,928 & 48.00 \\
 & Unknown & 184 & 0.01 \\
\midrule
\multirow{13}{*}{Age (years)} & Under 1 & 11,543 & 0.72 \\
 & 1--4 & 27,699 & 1.73 \\
 & 5--9 & 27,268 & 1.70 \\
 & 10--17 & 31,853 & 1.99 \\
 & 18--29 & 116,359 & 7.25 \\
 & 30--39 & 167,555 & 10.45 \\
 & 40--49 & 190,489 & 11.88 \\
 & 50--59 & 337,215 & 21.02 \\
 & 60--69 & 334,090 & 20.83 \\
 & 70--79 & 247,110 & 15.41 \\
 & 80--89 & 96,571 & 6.02 \\
 & \(\geq 90\) & 16,059 & 1.00 \\
 & Unknown & 199 & 0.01 \\
\midrule
\multicolumn{2}{@{}l}{\textbf{Total unique patients}} & 1,604,010 & 100.00 \\
\bottomrule
\end{tabular*}
\end{edpanel}

\begingroup
\footnotesize
\setlength{\tabcolsep}{3pt}
\renewcommand{\LTcaptype}{edcohortpart}
\refstepcounter{extendeddata}\label{tab:ed-admission-departments}
\begin{longtable}{@{}>{\raggedright\arraybackslash}p{\dimexpr\linewidth-93mm-6\tabcolsep\relax}
                    *{3}{>{\raggedleft\arraybackslash}p{31mm}}@{}}
\multicolumn{4}{c}{\textbf{Extended Data Table \theextendeddata. Distribution of hospital stays by admission department}} \\[3pt]
\toprule
\textbf{Admission department} & \textbf{Internal cohort, $N$ (\%)} & \textbf{External cohort, $N$ (\%)} & \textbf{Overall, $N$ (\%)} \\
\midrule
\endfirsthead
\multicolumn{4}{c}{\textbf{Extended Data Table \theextendeddata\ (continued). Distribution of hospital stays by admission department}} \\[3pt]
\toprule
\textbf{Admission department} & \textbf{Internal cohort, $N$ (\%)} & \textbf{External cohort, $N$ (\%)} & \textbf{Overall, $N$ (\%)} \\
\midrule
\endhead
\bottomrule
\endfoot
\bottomrule
\addlinespace[3pt]
\endlastfoot
Internal medicine & 220,592 (10.00) & 0 (0.00) & 220,592 (9.94) \\
Cardiology & 217,476 (9.86) & 2,394 (19.00) & 219,870 (9.91) \\
Orthopedics & 147,907 (6.70) & 537 (4.26) & 148,444 (6.69) \\
Neurology & 126,547 (5.74) & 1,369 (10.86) & 127,916 (5.76) \\
Gastroenterology & 113,754 (5.16) & 460 (3.65) & 114,214 (5.15) \\
Obstetrics and gynecology & 103,032 (4.67) & 204 (1.62) & 103,236 (4.65) \\
Urology & 90,778 (4.11) & 976 (7.74) & 91,754 (4.13) \\
Medical oncology & 85,121 (3.86) & 0 (0.00) & 85,121 (3.84) \\
\end{longtable}
\endgroup

\begin{edpanel}
\edheading{tab:ed-length-of-stay-distribution}{Length of stay and clinical event counts}
\centering
\begin{tabular*}{\linewidth}{@{\extracolsep{\fill}}llr@{}}
\toprule
\textbf{Characteristic} & \textbf{Category} & \textbf{Value} \\
\midrule
\multirow{9}{*}{Length of stay (days)} & \(<1\) & 99,316 \\
 & 1 to \(<3\) & 236,952 \\
 & 3 to \(<7\) & 924,556 \\
 & 7 to \(<14\) & 656,523 \\
 & 14 to \(<30\) & 251,581 \\
 & 30 to \(<60\) & 42,210 \\
 & \(\geq 60\) & 7,584 \\
 & Unknown & 285 \\
 & Total stays & 2,219,007 \\
\midrule
\multirow{3}{*}{Clinical events} & Stays with a matched event trajectory & 2,218,722 \\
 & Total events & 506,356,971 \\
 & Mean events per matched stay & 228.2 \\
\bottomrule
\end{tabular*}
\end{edpanel}

\begin{edpanel}
\edheading{tab:ed-modality-distribution}{Modality distribution}
\centering
\begin{tabular*}{\linewidth}{@{\extracolsep{\fill}}lrrrr@{}}
\toprule
\textbf{Modality} & \textbf{Subdomains} & \textbf{Distinct concepts} & \textbf{Entries} & \textbf{All entries (\%)} \\
\midrule
Laboratory & 37 & 8,585 & 618,776,266 & 82.02 \\
Medication & 17 & 7,384 & 107,986,826 & 14.31 \\
Diagnoses & 26 & 22,546 & 15,603,056 & 2.07 \\
Examinations & 18 & 164 & 10,359,216 & 1.37 \\
Procedures & 19 & 14,641 & 1,702,574 & 0.23 \\
\midrule
\textbf{All modalities} & 117 & 53,320 & 754,427,938 & 100.00 \\
\bottomrule
\end{tabular*}
\par\smallskip\raggedright
Counts cover both cohorts.
\end{edpanel}

\begingroup
\footnotesize
\setlength{\tabcolsep}{3pt}
\renewcommand{\arraystretch}{1.2}
\renewcommand{\LTcaptype}{edcohortpart}
\begin{longtable}{@{}>{\raggedright\arraybackslash}p{\dimexpr\linewidth-55mm-4\tabcolsep\relax}
                    >{\raggedleft\arraybackslash}p{23mm}>{\raggedleft\arraybackslash}p{32mm}@{}}
\multicolumn{3}{c}{\textbf{Extended Data Table \theextendeddata\ (continued). Modality distribution}} \\[3pt]
\toprule
\textbf{Subdomain} & \textbf{Entries} & \textbf{Within modality (\%)} \\
\midrule
\endhead
\bottomrule
\endfoot
\multicolumn{3}{@{}l}{\textbf{Laboratory} (618,776,266 entries)} \\*
Non-challenge chemistry & 292,130,751 & 47.21 \\
Hematology and cell counts & 180,235,787 & 29.13 \\
Other & 40,546,778 & 6.55 \\
Microbiology & 28,217,098 & 4.56 \\
Coagulation & 28,185,918 & 4.56 \\
Urinalysis & 27,416,588 & 4.43 \\
Specimen information & 10,799,886 & 1.75 \\
\end{longtable}
\endgroup

\begingroup
\edcompact
\renewcommand{\arraystretch}{1.04}
\renewcommand{\LTcaptype}{edcohortpart}
\refstepcounter{extendeddata}\label{tab:ed-benchmark-splits}
\begin{longtable}{@{}>{\raggedright\arraybackslash}p{31mm}>{\raggedright\arraybackslash}p{33mm}*{7}{r}@{}}
\multicolumn{9}{@{}>{\centering\arraybackslash}p{\linewidth}@{}}{%
\textbf{Extended Data Table \theextendeddata. Sample sizes, data splits and cohort distribution across benchmark tasks}} \\[3pt]
\toprule
 &  & \multicolumn{2}{c}{\textbf{Records by cohort}} & \multicolumn{4}{c}{\textbf{Records by split}} & \\
\cmidrule(lr){3-4} \cmidrule(lr){5-8}
\textbf{Task family} & \textbf{Task} & \textbf{Internal} & \textbf{External} & \textbf{Train} & \textbf{Val} & \textbf{Test/query} & \textbf{Total} & \shortstack[r]{\textbf{Time-stamped}\\\textbf{input events}} \\
\midrule
\endfirsthead
\multicolumn{9}{@{}>{\centering\arraybackslash}p{\linewidth}@{}}{%
\textbf{Extended Data Table \theextendeddata\ (continued). Sample sizes, data splits and cohort distribution across benchmark tasks}} \\[3pt]
\toprule
 &  & \multicolumn{2}{c}{\textbf{Records by cohort}} & \multicolumn{4}{c}{\textbf{Records by split}} & \\
\cmidrule(lr){3-4} \cmidrule(lr){5-8}
\textbf{Task family} & \textbf{Task} & \textbf{Internal} & \textbf{External} & \textbf{Train} & \textbf{Val} & \textbf{Test/query} & \textbf{Total} & \shortstack[r]{\textbf{Time-stamped}\\\textbf{input events}} \\
\midrule
\endhead
\bottomrule
\endfoot
\bottomrule
\addlinespace[3pt]
\multicolumn{9}{@{}p{\linewidth}@{}}{%
\textsuperscript{a}Each window includes 280 distinct diagnoses in the internal cohort and 216 in the external cohort (283 unique diagnoses across cohorts). Counts require at least one eligible diagnosis.
\textsuperscript{b}For supervised tasks, cohort record counts and input events refer to the test split.
\textsuperscript{c}Evaluated across five folds without a separate training split.
\textsuperscript{d}Comprises 38,809 distinct stays among 37,074 patients in the curated evaluation set, and 123,487 stays among 108,962 patients across the full benchmark.} \\
\endlastfoot
Discharge diagnosis prediction\textsuperscript{a} & At admission (0~h) & 5,615 & 930 & 12,990 & 2,193 & 6,545 & 21,728 & 0 \\*
 & At 24~h & 5,615 & 930 & 12,990 & 2,193 & 6,545 & 21,728 & 507,044 \\
\midrule
Laboratory abnormality grading & Hemoglobin (anemia) & 717 & 78 & 870 & 861 & 795 & 2,526 & 34,375 \\*
 & Potassium (hyperkalemia) & 1,703 & 197 & 2,035 & 2,019 & 1,900 & 5,954 & 438,390 \\*
 & Glucose (hypoglycemia) & 1,720 & 235 & 2,124 & 2,141 & 1,955 & 6,220 & 450,607 \\*
 & Sodium (hyponatremia) & 1,718 & 217 & 2,078 & 2,076 & 1,935 & 6,089 & 496,267 \\*
 & Platelet count (thrombocytopenia) & 1,686 & 150 & 1,963 & 1,957 & 1,836 & 5,756 & 156,453 \\
\midrule
AKI and sepsis prediction & Acute kidney injury & 1,073 & 143 & 3,585 & 1,186 & 1,216 & 5,987 & 96,150 \\
\end{longtable}
\endgroup

\begin{edpanel}
\edheading{tab:ed-lab-grade-thresholds}
  {Thresholds for laboratory abnormality grading}
\begin{tabularx}{\linewidth}
  {@{}>{\raggedright\arraybackslash}p{.22\linewidth}
       >{\raggedright\arraybackslash}p{.16\linewidth}
       *{4}{E}@{}}
  \toprule
  \textbf{Measurement (unit)} & \textbf{Target abnormality}
    & \textbf{Normal} & \textbf{Mild}
    & \textbf{Moderate} & \textbf{Severe} \\
  \midrule
  Hemoglobin (g/L) & Anemia
    & $\geq 120$ & $[110,120)$ & $[70,110)$ & $< 70$ \\
  Potassium (mmol/L) & Hyperkalemia
    & $\leq 5.5$ & $(5.5,6.0]$ & $(6.0,7.0]$ & $> 7.0$ \\
  Glucose (mmol/L) & Hypoglycemia
    & $\geq 3.9$ & $[3.5,3.9)$ & $[3.0,3.5)$ & $< 3.0$ \\
  Sodium (mmol/L) & Hyponatremia
    & $\geq 135$ & $[130,135)$ & $[125,130)$ & $< 125$ \\
  Platelet count ($10^9$/L) & Thrombocytopenia
    & $\geq 150$ & $[100,150)$ & $[50,100)$ & $< 50$ \\
  \bottomrule
\end{tabularx}
\end{edpanel}
\begin{edpanel}
\edheading{tab:ed-care-pathway-definitions}
  {Care-pathway retrieval definitions}
\begin{tabularx}{\linewidth}
  {@{}>{\raggedright\arraybackslash}p{.22\linewidth}
       >{\raggedright\arraybackslash}X
       >{\raggedright\arraybackslash}X@{}}
  \toprule
  \textbf{Target disease} & \textbf{Medication criterion}
    & \textbf{Procedure criterion} \\
  \midrule
  Coronary heart disease & Aspirin & Primary percutaneous coronary intervention \\
  Hypertension & Amlodipine & \edmissing \\
  Type 2 diabetes & Metformin & \edmissing \\
  Cerebral infarction & Alteplase & Endovascular mechanical thrombectomy \\
  Lumbar disc herniation & \edmissing & Lumbar discectomy \\
  Lumbar spinal stenosis & \edmissing & Lumbar spinal canal decompression \\
  Osteoporosis & Alendronate & \edmissing \\
  Renal cyst & \edmissing & Laparoscopic renal cyst decortication \\
  Chronic gastritis & Amoxicillin & \edmissing \\
  Colonic polyp & \edmissing & Endoscopic cold-snare polypectomy \\
  Gastrointestinal bleeding & Pantoprazole & Endoscopic hemostatic clipping \\
  Kidney stones & \edmissing & Percutaneous nephrolithotomy \\
  Benign prostatic hyperplasia & Tamsulosin & Transurethral resection of the prostate \\
  Hydronephrosis & \edmissing & Ureteral stent placement \\
  Uterine fibroids & Tranexamic acid & Myomectomy \\
  Pneumonia & Amoxicillin & \edmissing \\
  Gallstones & \edmissing & Laparoscopic cholecystectomy \\
  Acute appendicitis & Ceftriaxone plus metronidazole & Laparoscopic appendectomy \\
  \bottomrule
\end{tabularx}
\end{edpanel}

\clearpage
\subsection*{Downstream evaluation}

\begin{edpanel}
\edheading{tab:ed-primary-baseline}{Discharge diagnosis prediction at admission}
\edcompact
\begin{tabularx}{\linewidth}{@{}>{\raggedright\arraybackslash}p{25mm}*{4}{E}@{}}
\toprule
  & \multicolumn{2}{c}{\textbf{Internal}} & \multicolumn{2}{c}{\textbf{External}} \\
  \cmidrule(lr){2-3} \cmidrule(lr){4-5}
\textbf{Model} & \shortstack{\textbf{Macro}\\\textbf{AUROC}} & \shortstack{\textbf{Macro}\\\textbf{AUPRC}} & \shortstack{\textbf{Macro}\\\textbf{AUROC}} & \shortstack{\textbf{Macro}\\\textbf{AUPRC}} \\
\midrule
Age + Sex & \edscore{0.6348}{0.0026} & \edscore{0.0300}{0.0007} & \edscore{0.5974}{0.0074} & \edscore{0.0308}{0.0023} \\
CLMBR-T & \edscore{0.6394}{0.0027} & \edscore{0.0321}{0.0008} & \edscore{0.6029}{0.0073} & \edscore{0.0345}{0.0031} \\
MOTOR-T & \edscore{0.6360}{0.0027} & \edscore{0.0335}{0.0009} & \edscore{0.5949}{0.0076} & \edscore{0.0369}{0.0033} \\
GatorTron & \edscore{0.7302}{0.0024} & \edscore{0.1033}{0.0022} & \edscore{0.6795}{0.0070} & \edscore{0.0689}{0.0049} \\
BCModernBERT & \edscore{0.7950}{0.0023} & \edscore{0.1624}{0.0030} & \edscore{0.7713}{0.0062} & \edscore{0.1406}{0.0071} \\
PubMedBERT & \edscore{0.7649}{0.0024} & \edscore{0.1227}{0.0025} & \edscore{0.7296}{0.0067} & \edscore{0.1026}{0.0066} \\
EHRMamba & \edscore{0.6399}{0.0027} & \edscore{0.0331}{0.0008} & \edscore{0.6000}{0.0074} & \edscore{0.0319}{0.0030} \\
OpenAI embedding 3 & \edscore{\underline{0.8242}}{0.0021} & \edscore{\underline{0.2102}}{0.0032} & \edscore{\underline{0.8182}}{0.0062} & \edscore{\underline{0.2079}}{0.0088} \\
\methodname & \edscore{\mathbf{0.8651}}{0.0018} & \edscore{\mathbf{0.2397}}{0.0034} & \edscore{\mathbf{0.8493}}{0.0051} & \edscore{\mathbf{0.2344}}{0.0091} \\
\bottomrule
\end{tabularx}
\end{edpanel}

\begin{edpanel}
\edheading{tab:ed-primary-24h}{Discharge diagnosis prediction at 24~h}
\edcompact
\begin{tabularx}{\linewidth}{@{}>{\raggedright\arraybackslash}p{25mm}*{4}{E}@{}}
\toprule
  & \multicolumn{2}{c}{\textbf{Internal}} & \multicolumn{2}{c}{\textbf{External}} \\
  \cmidrule(lr){2-3} \cmidrule(lr){4-5}
\textbf{Model} & \shortstack{\textbf{Macro}\\\textbf{AUROC}} & \shortstack{\textbf{Macro}\\\textbf{AUPRC}} & \shortstack{\textbf{Macro}\\\textbf{AUROC}} & \shortstack{\textbf{Macro}\\\textbf{AUPRC}} \\
\midrule
Age + Sex & \edscore{0.6348}{0.0026} & \edscore{0.0300}{0.0007} & \edscore{0.5974}{0.0074} & \edscore{0.0308}{0.0023} \\
CLMBR-T & \edscore{0.7101}{0.0026} & \edscore{0.0699}{0.0017} & \edscore{0.6484}{0.0070} & \edscore{0.0630}{0.0042} \\
MOTOR-T & \edscore{0.7271}{0.0026} & \edscore{0.0717}{0.0018} & \edscore{0.6880}{0.0070} & \edscore{0.0699}{0.0045} \\
GatorTron & \edscore{0.7462}{0.0024} & \edscore{0.1069}{0.0022} & \edscore{0.7058}{0.0068} & \edscore{0.0827}{0.0056} \\
BCModernBERT & \edscore{0.7844}{0.0024} & \edscore{0.1361}{0.0027} & \edscore{0.7640}{0.0064} & \edscore{0.1171}{0.0061} \\
PubMedBERT & \edscore{0.7713}{0.0023} & \edscore{0.1173}{0.0024} & \edscore{0.7458}{0.0065} & \edscore{0.1066}{0.0071} \\
EHRMamba & \edscore{0.8038}{0.0022} & \edscore{0.1352}{0.0026} & \edscore{0.7947}{0.0060} & \edscore{0.1411}{0.0072} \\
OpenAI embedding 3 & \edscore{\underline{0.8166}}{0.0021} & \edscore{\underline{0.1826}}{0.0030} & \edscore{\underline{0.8141}}{0.0059} & \edscore{\underline{0.1814}}{0.0084} \\
\methodname & \edscore{\mathbf{0.8677}}{0.0018} & \edscore{\mathbf{0.2327}}{0.0034} & \edscore{\mathbf{0.8612}}{0.0045} & \edscore{\mathbf{0.2369}}{0.0091} \\
\bottomrule
\end{tabularx}
\end{edpanel}

\begingroup
\footnotesize
\setlength{\tabcolsep}{2pt}
\renewcommand{\arraystretch}{1.03}
\renewcommand{\LTcaptype}{edcohortpart}
\refstepcounter{extendeddata}\label{tab:ed-primary-diseases}
\begin{longtable}{@{}>{\raggedright\arraybackslash}m{38mm}>{\raggedright\arraybackslash}m{34mm}*{4}{>{\centering\arraybackslash}m{\dimexpr(\linewidth-38mm-34mm-10\tabcolsep)/4\relax}}@{}}
\multicolumn{6}{@{}c@{}}{\textbf{Extended Data Table \theextendeddata. The 20 most frequent discharge diagnoses (Internal)}} \\[3pt]
\toprule
\shortstack[l]{\textbf{Diagnosis}\\(positive test records, $n$)} & \textbf{Model} & \shortstack{\textbf{AUROC}\\(admission\\background)} & \shortstack{\textbf{AUPRC}\\(admission\\background)} & \shortstack{\textbf{AUROC}\\(at 24 h)} & \shortstack{\textbf{AUPRC}\\(at 24 h)} \\
\midrule
\endfirsthead
\multicolumn{6}{@{}c@{}}{\textbf{Extended Data Table \theextendeddata\ (continued). The 20 most frequent discharge diagnoses (Internal)}} \\[3pt]
\toprule
\shortstack[l]{\textbf{Diagnosis}\\(positive test records, $n$)} & \textbf{Model} & \shortstack{\textbf{AUROC}\\(admission\\background)} & \shortstack{\textbf{AUPRC}\\(admission\\background)} & \shortstack{\textbf{AUROC}\\(at 24 h)} & \shortstack{\textbf{AUPRC}\\(at 24 h)} \\
\midrule
\endhead
\bottomrule
\endfoot
Type 2 diabetes mellitus ($n=304$) & \shortstack[l]{\strut Age + Sex\\\strut EHRMamba\\\strut OpenAI embedding 3\\\strut \methodname} & \shortstack[c]{\strut \edscore{0.5000}{0.0207}\\\strut \edscore{0.5629}{0.0201}\\\strut \edscore{\underline{0.7507}}{0.0207}\\\strut \edscore{\mathbf{0.8030}}{0.0165}} & \shortstack[c]{\strut \edscore{0.0556}{0.0053}\\\strut \edscore{0.0661}{0.0064}\\\strut \edscore{\underline{0.2450}}{0.0254}\\\strut \edscore{\mathbf{0.2810}}{0.0268}} & \shortstack[c]{\strut \edscore{0.5000}{0.0207}\\\strut \edscore{\underline{0.8084}}{0.0133}\\\strut \edscore{0.8080}{0.0160}\\\strut \edscore{\mathbf{0.8146}}{0.0149}} & \shortstack[c]{\strut \edscore{0.0556}{0.0053}\\\strut \edscore{0.2312}{0.0264}\\\strut \edscore{\mathbf{0.2901}}{0.0298}\\\strut \edscore{\underline{0.2803}}{0.0268}} \\
\specialrule{0.2pt}{0.7pt}{0.7pt}
Hyperlipidemia ($n=270$) & \shortstack[l]{\strut Age + Sex\\\strut EHRMamba\\\strut OpenAI embedding 3\\\strut \methodname} & \shortstack[c]{\strut \edscore{0.5790}{0.0190}\\\strut \edscore{0.5731}{0.0198}\\\strut \edscore{\underline{0.7452}}{0.0160}\\\strut \edscore{\mathbf{0.7739}}{0.0159}} & \shortstack[c]{\strut \edscore{0.0993}{0.0135}\\\strut \edscore{0.0811}{0.0094}\\\strut \edscore{\underline{0.1814}}{0.0230}\\\strut \edscore{\mathbf{0.2178}}{0.0261}} & \shortstack[c]{\strut \edscore{0.5790}{0.0190}\\\strut \edscore{\underline{0.7740}}{0.0129}\\\strut \edscore{0.7655}{0.0150}\\\strut \edscore{\mathbf{0.7956}}{0.0128}} & \shortstack[c]{\strut \edscore{0.0993}{0.0135}\\\strut \edscore{0.1701}{0.0193}\\\strut \edscore{\underline{0.1732}}{0.0203}\\\strut \edscore{\mathbf{0.2355}}{0.0268}} \\
\end{longtable}
\clearpage
\refstepcounter{extendeddata}\label{tab:ed-primary-diseases-external}
\begin{longtable}{@{}>{\raggedright\arraybackslash}m{38mm}>{\raggedright\arraybackslash}m{34mm}*{4}{>{\centering\arraybackslash}m{\dimexpr(\linewidth-38mm-34mm-10\tabcolsep)/4\relax}}@{}}
\multicolumn{6}{@{}c@{}}{\textbf{Extended Data Table \theextendeddata. The 20 most frequent discharge diagnoses (External)}} \\[3pt]
\toprule
\shortstack[l]{\textbf{Diagnosis}\\(positive test records, $n$)} & \textbf{Model} & \shortstack{\textbf{AUROC}\\(admission\\background)} & \shortstack{\textbf{AUPRC}\\(admission\\background)} & \shortstack{\textbf{AUROC}\\(at 24 h)} & \shortstack{\textbf{AUPRC}\\(at 24 h)} \\
\midrule
\endfirsthead
\multicolumn{6}{@{}c@{}}{\textbf{Extended Data Table \theextendeddata\ (continued). The 20 most frequent discharge diagnoses (External)}} \\[3pt]
\toprule
\shortstack[l]{\textbf{Diagnosis}\\(positive test records, $n$)} & \textbf{Model} & \shortstack{\textbf{AUROC}\\(admission\\background)} & \shortstack{\textbf{AUPRC}\\(admission\\background)} & \shortstack{\textbf{AUROC}\\(at 24 h)} & \shortstack{\textbf{AUPRC}\\(at 24 h)} \\
\midrule
\endhead
\bottomrule
\endfoot
Pulmonary emphysema ($n=92$) & \shortstack[l]{\strut Age + Sex\\\strut EHRMamba\\\strut OpenAI embedding 3\\\strut \methodname} & \shortstack[c]{\strut \edscore{0.6411}{0.0260}\\\strut \edscore{0.6048}{0.0274}\\\strut \edscore{\underline{0.7329}}{0.0245}\\\strut \edscore{\mathbf{0.7536}}{0.0257}} & \shortstack[c]{\strut \edscore{0.1319}{0.0191}\\\strut \edscore{0.1218}{0.0179}\\\strut \edscore{\underline{0.2007}}{0.0329}\\\strut \edscore{\mathbf{0.3223}}{0.0471}} & \shortstack[c]{\strut \edscore{0.6411}{0.0260}\\\strut \edscore{\underline{0.7480}}{0.0242}\\\strut \edscore{\mathbf{0.7483}}{0.0252}\\\strut \edscore{0.7406}{0.0251}} & \shortstack[c]{\strut \edscore{0.1319}{0.0191}\\\strut \edscore{\underline{0.2176}}{0.0348}\\\strut \edscore{\mathbf{0.2243}}{0.0346}\\\strut \edscore{0.2170}{0.0350}} \\
\specialrule{0.2pt}{0.7pt}{0.7pt}
Bronchitis ($n=82$) & \shortstack[l]{\strut Age + Sex\\\strut EHRMamba\\\strut OpenAI embedding 3\\\strut \methodname} & \shortstack[c]{\strut \edscore{0.6079}{0.0290}\\\strut \edscore{0.5986}{0.0286}\\\strut \edscore{\underline{0.7949}}{0.0232}\\\strut \edscore{\mathbf{0.8148}}{0.0208}} & \shortstack[c]{\strut \edscore{0.1114}{0.0187}\\\strut \edscore{0.1054}{0.0166}\\\strut \edscore{\underline{0.2739}}{0.0433}\\\strut \edscore{\mathbf{0.3581}}{0.0521}} & \shortstack[c]{\strut \edscore{0.6079}{0.0290}\\\strut \edscore{\mathbf{0.7978}}{0.0250}\\\strut \edscore{0.7510}{0.0253}\\\strut \edscore{\underline{0.7887}}{0.0203}} & \shortstack[c]{\strut \edscore{0.1114}{0.0187}\\\strut \edscore{\underline{0.2427}}{0.0371}\\\strut \edscore{0.1997}{0.0342}\\\strut \edscore{\mathbf{0.2517}}{0.0425}} \\
\end{longtable}
\endgroup

\flushbottom
\begin{edpanel}
\edheading{tab:ed-lab-grading-internal}{Laboratory abnormality grading (Internal)}
\begin{tabularx}{\linewidth}{@{}M*{6}{E}@{}}
  \toprule
  & \multicolumn{2}{c}{\textbf{Overall}} & \multicolumn{2}{c}{\shortstack{\textbf{Anemia}}} & \multicolumn{2}{c}{\shortstack{\textbf{Hyperkalemia}}} \\
  \cmidrule(lr){2-3} \cmidrule(lr){4-5} \cmidrule(lr){6-7}
  \textbf{Model} & \textbf{Macro AUROC} & \textbf{Macro F1} & \textbf{Macro AUROC} & \textbf{Macro F1} & \textbf{Macro AUROC} & \textbf{Macro F1} \\
  \midrule
  Age + Sex & \edscore{0.5760}{0.0082} & \edscore{0.2347}{0.0024} & \edscore{0.6145}{0.0186} & \edscore{0.2624}{0.0119} & \edscore{0.5323}{0.0202} & \edscore{0.2300}{0.0013} \\
  CLMBR-T & \edscore{0.6510}{0.0090} & \edscore{0.2460}{0.0034} & \edscore{0.6259}{0.0197} & \edscore{0.2751}{0.0132} & \edscore{0.6501}{0.0199} & \edscore{0.2339}{0.0037} \\
  MOTOR-T & \edscore{0.6261}{0.0086} & \edscore{0.2557}{0.0061} & \edscore{0.6339}{0.0187} & \edscore{0.2959}{0.0193} & \edscore{0.6561}{0.0205} & \edscore{0.2437}{0.0079} \\
  GatorTron & \edscore{0.6394}{0.0083} & \edscore{0.2568}{0.0054} & \edscore{0.6001}{0.0175} & \edscore{0.2972}{0.0141} & \edscore{0.6653}{0.0203} & \edscore{0.2619}{0.0119} \\
  BCModernBERT & \edscore{0.6359}{0.0088} & \edscore{0.2695}{0.0069} & \edscore{0.6467}{0.0175} & \edscore{0.2777}{0.0135} & \edscore{0.6409}{0.0235} & \edscore{0.2359}{0.0060} \\
  PubMedBERT & \edscore{0.6392}{0.0086} & \edscore{0.2455}{0.0037} & \edscore{0.6488}{0.0183} & \edscore{0.2765}{0.0132} & \edscore{0.6452}{0.0239} & \edscore{0.2698}{0.0129} \\
\bottomrule
\end{tabularx}
\end{edpanel}

\begin{edpanel}
\edcontinued{Laboratory abnormality grading (Internal)}
\begin{tabularx}{\linewidth}{@{}M*{6}{E}@{}}
  \toprule
  & \multicolumn{2}{c}{\shortstack{\textbf{Hypoglycemia}}} & \multicolumn{2}{c}{\shortstack{\textbf{Hyponatremia}}} & \multicolumn{2}{c}{\shortstack{\textbf{Thrombocytopenia}}} \\
  \cmidrule(lr){2-3} \cmidrule(lr){4-5} \cmidrule(lr){6-7}
  \textbf{Model} & \textbf{Macro AUROC} & \textbf{Macro F1} & \textbf{Macro AUROC} & \textbf{Macro F1} & \textbf{Macro AUROC} & \textbf{Macro F1} \\
  \midrule
  Age + Sex & \edscore{0.5930}{0.0174} & \edscore{0.2276}{0.0013} & \edscore{0.5740}{0.0181} & \edscore{0.2272}{0.0013} & \edscore{0.5660}{0.0186} & \edscore{0.2265}{0.0014} \\
  CLMBR-T & \edscore{0.6267}{0.0182} & \edscore{0.2313}{0.0038} & \edscore{0.6765}{0.0210} & \edscore{0.2574}{0.0080} & \edscore{0.6759}{0.0211} & \edscore{0.2324}{0.0044} \\
  MOTOR-T & \edscore{0.5625}{0.0175} & \edscore{\underline{0.2367}}{0.0058} & \edscore{0.6191}{0.0202} & \edscore{0.2421}{0.0075} & \edscore{0.6590}{0.0199} & \edscore{0.2600}{0.0198} \\
  GatorTron & \edscore{0.6249}{0.0180} & \edscore{0.2264}{0.0014} & \edscore{0.6662}{0.0171} & \edscore{0.2268}{0.0014} & \edscore{0.6407}{0.0193} & \edscore{0.2719}{0.0198} \\
  BCModernBERT & \edscore{0.6288}{0.0166} & \edscore{0.2362}{0.0064} & \edscore{0.6433}{0.0198} & \edscore{\underline{0.2848}}{0.0203} & \edscore{0.6199}{0.0194} & \edscore{0.3127}{0.0225} \\
  PubMedBERT & \edscore{0.6123}{0.0167} & \edscore{0.2274}{0.0013} & \edscore{0.6458}{0.0198} & \edscore{0.2272}{0.0013} & \edscore{0.6436}{0.0174} & \edscore{0.2264}{0.0014} \\
\bottomrule
\end{tabularx}
\end{edpanel}

\begin{edpanel}
\edheading{tab:ed-lab-grading-external}{Laboratory abnormality grading (External)}
\begin{tabularx}{\linewidth}{@{}M*{6}{E}@{}}
  \toprule
  & \multicolumn{2}{c}{\textbf{Overall}} & \multicolumn{2}{c}{\shortstack{\textbf{Anemia}}} & \multicolumn{2}{c}{\shortstack{\textbf{Hyperkalemia}}} \\
  \cmidrule(lr){2-3} \cmidrule(lr){4-5} \cmidrule(lr){6-7}
  \textbf{Model} & \textbf{Macro AUROC} & \textbf{Macro F1} & \textbf{Macro AUROC} & \textbf{Macro F1} & \textbf{Macro AUROC} & \textbf{Macro F1} \\
  \midrule
  Age + Sex & \edscore{0.5131}{0.0266} & \edscore{0.2187}{0.0024} & \edscore{0.4873}{0.0866} & \edscore{0.2000}{0.0097} & \edscore{0.5762}{0.0501} & \edscore{0.2218}{0.0045} \\
  CLMBR-T & \edscore{0.5817}{0.0204} & \edscore{0.2238}{0.0051} & \edscore{0.5661}{0.0535} & \edscore{0.2000}{0.0097} & \edscore{0.5884}{0.0437} & \edscore{0.2475}{0.0225} \\
  MOTOR-T & \edscore{0.5740}{0.0237} & \edscore{0.2455}{0.0105} & \edscore{0.5359}{0.0619} & \edscore{0.2000}{0.0097} & \edscore{0.5676}{0.0516} & \edscore{0.2822}{0.0396} \\
  GatorTron & \edscore{0.6078}{0.0223} & \edscore{0.2158}{0.0025} & \edscore{0.6038}{0.0652} & \edscore{0.1977}{0.0099} & \edscore{0.6738}{0.0424} & \edscore{0.2190}{0.0047} \\
  BCModernBERT & \edscore{0.6052}{0.0230} & \edscore{0.2516}{0.0144} & \edscore{0.4830}{0.0827} & \edscore{0.2000}{0.0097} & \edscore{0.6953}{0.0406} & \edscore{0.2218}{0.0045} \\
  PubMedBERT & \edscore{0.6129}{0.0247} & \edscore{0.2533}{0.0111} & \edscore{0.6049}{0.0618} & \edscore{\mathbf{0.2992}}{0.0381} & \edscore{0.6749}{0.0499} & \edscore{0.2218}{0.0045} \\
\bottomrule
\end{tabularx}
\end{edpanel}

\begin{edpanel}
\edcontinued{Laboratory abnormality grading (External)}
\begin{tabularx}{\linewidth}{@{}M*{6}{E}@{}}
  \toprule
  & \multicolumn{2}{c}{\shortstack{\textbf{Hypoglycemia}}} & \multicolumn{2}{c}{\shortstack{\textbf{Hyponatremia}}} & \multicolumn{2}{c}{\shortstack{\textbf{Thrombocytopenia}}} \\
  \cmidrule(lr){2-3} \cmidrule(lr){4-5} \cmidrule(lr){6-7}
  \textbf{Model} & \textbf{Macro AUROC} & \textbf{Macro F1} & \textbf{Macro AUROC} & \textbf{Macro F1} & \textbf{Macro AUROC} & \textbf{Macro F1} \\
  \midrule
  Age + Sex & \edscore{0.5297}{0.0491} & \edscore{\underline{0.2242}}{0.0039} & \edscore{0.4696}{0.0459} & \edscore{0.2204}{0.0043} & \edscore{0.5029}{0.0555} & \edscore{0.2273}{0.0046} \\
  CLMBR-T & \edscore{0.5224}{0.0400} & \edscore{\underline{0.2242}}{0.0039} & \edscore{0.6580}{0.0363} & \edscore{0.2204}{0.0043} & \edscore{0.5738}{0.0566} & \edscore{0.2271}{0.0046} \\
  MOTOR-T & \edscore{0.5219}{0.0435} & \edscore{\underline{0.2242}}{0.0039} & \edscore{0.6681}{0.0330} & \edscore{\underline{0.2940}}{0.0322} & \edscore{0.5764}{0.0689} & \edscore{0.2273}{0.0046} \\
  GatorTron & \edscore{0.4379}{0.0430} & \edscore{\underline{0.2242}}{0.0039} & \edscore{0.6779}{0.0478} & \edscore{0.2182}{0.0045} & \edscore{0.6455}{0.0512} & \edscore{0.2197}{0.0053} \\
  BCModernBERT & \edscore{0.4541}{0.0397} & \edscore{\underline{0.2242}}{0.0039} & \edscore{0.6558}{0.0435} & \edscore{0.2204}{0.0043} & \edscore{\underline{0.7376}}{0.0444} & \edscore{\underline{0.3918}}{0.0716} \\
  PubMedBERT & \edscore{0.5279}{0.0471} & \edscore{\underline{0.2242}}{0.0039} & \edscore{0.6059}{0.0496} & \edscore{0.2204}{0.0043} & \edscore{0.6509}{0.0588} & \edscore{0.3012}{0.0417} \\
\bottomrule
\end{tabularx}
\end{edpanel}

\begin{edpanel}
\edheading{tab:ed-onset-internal}{AKI and sepsis prediction (Internal)}
\begin{tabularx}{\linewidth}{@{}M*{6}{E}@{}}
  \toprule
  & \multicolumn{2}{c}{\textbf{Overall}} & \multicolumn{2}{c}{\shortstack{\textbf{Acute kidney injury}}} & \multicolumn{2}{c}{\shortstack{\textbf{Sepsis}}} \\
  \cmidrule(lr){2-3} \cmidrule(lr){4-5} \cmidrule(lr){6-7}
  \textbf{Model} & \textbf{AUROC} & \textbf{AUPRC} & \textbf{AUROC} & \textbf{AUPRC} & \textbf{AUROC} & \textbf{AUPRC} \\
  \midrule
  Age + Sex & \edscore{0.6558}{0.0125} & \edscore{0.3171}{0.0175} & \edscore{0.6667}{0.0208} & \edscore{0.3525}{0.0307} & \edscore{0.6449}{0.0135} & \edscore{0.2816}{0.0168} \\
  CLMBR-T & \edscore{0.7582}{0.0114} & \edscore{0.4806}{0.0219} & \edscore{0.7820}{0.0187} & \edscore{0.5501}{0.0367} & \edscore{0.7344}{0.0126} & \edscore{0.4110}{0.0236} \\
  MOTOR-T & \edscore{0.7592}{0.0110} & \edscore{0.4452}{0.0216} & \edscore{0.7722}{0.0185} & \edscore{0.4937}{0.0373} & \edscore{0.7461}{0.0121} & \edscore{0.3966}{0.0226} \\
  GatorTron & \edscore{0.8090}{0.0095} & \edscore{0.5421}{0.0201} & \edscore{0.8370}{0.0159} & \edscore{\underline{0.6291}}{0.0329} & \edscore{0.7810}{0.0112} & \edscore{0.4552}{0.0244} \\
  BCModernBERT & \edscore{0.8086}{0.0099} & \edscore{0.5267}{0.0214} & \edscore{0.8206}{0.0168} & \edscore{0.5872}{0.0354} & \edscore{0.7966}{0.0108} & \edscore{0.4663}{0.0243} \\
  PubMedBERT & \edscore{0.8117}{0.0098} & \edscore{0.5334}{0.0223} & \edscore{0.8227}{0.0168} & \edscore{0.5727}{0.0371} & \edscore{0.8008}{0.0110} & \edscore{\underline{0.4941}}{0.0249} \\
\bottomrule
\end{tabularx}
\end{edpanel}

\begin{edpanel}
\edheading{tab:ed-onset-external}{AKI and sepsis prediction (External)}
\begin{tabularx}{\linewidth}{@{}M*{6}{E}@{}}
  \toprule
  & \multicolumn{2}{c}{\textbf{Overall}} & \multicolumn{2}{c}{\shortstack{\textbf{Acute kidney injury}}} & \multicolumn{2}{c}{\shortstack{\textbf{Sepsis}}} \\
  \cmidrule(lr){2-3} \cmidrule(lr){4-5} \cmidrule(lr){6-7}
  \textbf{Model} & \textbf{AUROC} & \textbf{AUPRC} & \textbf{AUROC} & \textbf{AUPRC} & \textbf{AUROC} & \textbf{AUPRC} \\
  \midrule
  Age + Sex & \edscore{0.5852}{0.0773} & \edscore{0.1539}{0.0373} & \edscore{0.4792}{0.1471} & \edscore{0.0840}{0.0605} & \edscore{0.6912}{0.0353} & \edscore{0.2238}{0.0448} \\
  CLMBR-T & \edscore{\underline{0.7973}}{0.0314} & \edscore{0.2968}{0.0615} & \edscore{\underline{0.8417}}{0.0508} & \edscore{0.2086}{0.1016} & \edscore{0.7529}{0.0356} & \edscore{0.3851}{0.0677} \\
  MOTOR-T & \edscore{0.7884}{0.0373} & \edscore{0.2981}{0.0649} & \edscore{0.8204}{0.0612} & \edscore{0.2061}{0.1084} & \edscore{0.7565}{0.0402} & \edscore{0.3900}{0.0683} \\
  GatorTron & \edscore{0.7006}{0.0590} & \edscore{0.2940}{0.0769} & \edscore{0.6935}{0.1093} & \edscore{0.2235}{0.1406} & \edscore{0.7077}{0.0430} & \edscore{0.3645}{0.0688} \\
  BCModernBERT & \edscore{0.7418}{0.0459} & \edscore{0.2638}{0.0475} & \edscore{0.7435}{0.0833} & \edscore{0.1369}{0.0657} & \edscore{0.7401}{0.0385} & \edscore{0.3908}{0.0679} \\
  PubMedBERT & \edscore{0.7423}{0.0454} & \edscore{0.3192}{0.0743} & \edscore{0.7120}{0.0825} & \edscore{0.2211}{0.1274} & \edscore{0.7726}{0.0356} & \edscore{\underline{0.4172}}{0.0701} \\
\bottomrule
\end{tabularx}
\end{edpanel}

\begin{edpanel}
\edheading{tab:ed-escalation}{Surgical grade prediction}
\edcompact
\begin{tabularx}{\linewidth}{@{}>{\raggedright\arraybackslash}p{25mm}*{4}{E}@{}}
\toprule
  & \multicolumn{2}{c}{\textbf{Internal}} & \multicolumn{2}{c}{\textbf{External}} \\
  \cmidrule(lr){2-3} \cmidrule(lr){4-5}
\textbf{Model} & \textbf{AUROC} & \textbf{AUPRC} & \textbf{AUROC} & \textbf{AUPRC} \\
\midrule
Age + Sex & \edscore{0.7371}{0.0346} & \edscore{0.5462}{0.0590} & \edscore{0.6962}{0.1012} & \edscore{0.7499}{0.1002} \\
CLMBR-T & \edscore{0.8433}{0.0282} & \edscore{0.7216}{0.0535} & \edscore{0.8038}{0.0824} & \edscore{0.8446}{0.0795} \\
MOTOR-T & \edscore{0.8782}{0.0227} & \edscore{0.7801}{0.0448} & \edscore{0.9423}{0.0401} & \edscore{0.9690}{0.0234} \\
GatorTron & \edscore{0.8290}{0.0279} & \edscore{0.6878}{0.0551} & \edscore{0.7654}{0.0887} & \edscore{0.8535}{0.0680} \\
BCModernBERT & \edscore{0.8981}{0.0208} & \edscore{0.8189}{0.0385} & \edscore{0.8423}{0.0711} & \edscore{0.9150}{0.0446} \\
PubMedBERT & \edscore{0.8947}{0.0231} & \edscore{0.8400}{0.0341} & \edscore{0.8962}{0.0574} & \edscore{0.9371}{0.0401} \\
EHRMamba & \edscore{0.8134}{0.0305} & \edscore{0.6899}{0.0560} & \edscore{0.8942}{0.0555} & \edscore{0.9385}{0.0375} \\
OpenAI embedding 3 & \edscore{\underline{0.9547}}{0.0132} & \edscore{\underline{0.9144}}{0.0277} & \edscore{\underline{0.9538}}{0.0333} & \edscore{\underline{0.9723}}{0.0213} \\
\methodname & \edscore{\mathbf{0.9739}}{0.0082} & \edscore{\mathbf{0.9534}}{0.0152} & \edscore{\mathbf{0.9808}}{0.0194} & \edscore{\mathbf{0.9892}}{0.0114} \\
\bottomrule
\end{tabularx}
\end{edpanel}

\begin{edpanel}
\edheading{tab:ed-mortality}{In-hospital mortality prediction}
\edcompact
\begin{tabularx}{\linewidth}{@{}>{\raggedright\arraybackslash}p{25mm}*{2}{E}@{}}
\toprule
  & \multicolumn{2}{c}{\textbf{Internal}} \\
  \cmidrule(lr){2-3}
\textbf{Model} & \textbf{AUROC} & \textbf{AUPRC} \\
\midrule
Age + Sex & \edscore{0.8097}{0.0173} & \edscore{0.6581}{0.0309} \\
CLMBR-T & \edscore{0.8991}{0.0121} & \edscore{0.7179}{0.0363} \\
MOTOR-T & \edscore{0.8948}{0.0126} & \edscore{0.7622}{0.0283} \\
GatorTron & \edscore{0.9170}{0.0107} & \edscore{0.7878}{0.0278} \\
BCModernBERT & \edscore{0.8799}{0.0145} & \edscore{0.7535}{0.0294} \\
PubMedBERT & \edscore{0.8763}{0.0135} & \edscore{0.7226}{0.0311} \\
EHRMamba & \edscore{0.9173}{0.0104} & \edscore{0.7740}{0.0319} \\
OpenAI embedding 3 & \edscore{\mathbf{0.9377}}{0.0082} & \edscore{\mathbf{0.8317}}{0.0234} \\
\methodname & \edscore{\underline{0.9339}}{0.0094} & \edscore{\underline{0.8155}}{0.0303} \\
\bottomrule
\end{tabularx}
\end{edpanel}

\begin{edpanel}
\edheading{tab:ed-stay-classification}{Prolonged hospital stay prediction}
\edcompact
\begin{tabularx}{\linewidth}{@{}>{\raggedright\arraybackslash}p{25mm}*{4}{E}@{}}
\toprule
  & \multicolumn{2}{c}{\textbf{Internal}} & \multicolumn{2}{c}{\textbf{External}} \\
  \cmidrule(lr){2-3} \cmidrule(lr){4-5}
\textbf{Model} & \textbf{AUROC} & \textbf{AUPRC} & \textbf{AUROC} & \textbf{AUPRC} \\
\midrule
Age + Sex & \edscore{0.6785}{0.0182} & \edscore{0.4699}{0.0280} & \edscore{0.4681}{0.0802} & \edscore{0.4780}{0.0873} \\
CLMBR-T & \edscore{0.7141}{0.0174} & \edscore{0.5217}{0.0295} & \edscore{0.5986}{0.0802} & \edscore{0.5186}{0.0971} \\
MOTOR-T & \edscore{0.7209}{0.0170} & \edscore{0.5455}{0.0295} & \edscore{0.5319}{0.0806} & \edscore{0.5235}{0.0930} \\
GatorTron & \edscore{0.7356}{0.0163} & \edscore{0.5326}{0.0295} & \edscore{\underline{0.6458}}{0.0796} & \edscore{\underline{0.5944}}{0.0989} \\
BCModernBERT & \edscore{0.7149}{0.0177} & \edscore{0.5212}{0.0293} & \edscore{0.6444}{0.0767} & \edscore{0.5834}{0.0996} \\
PubMedBERT & \edscore{0.7174}{0.0170} & \edscore{0.5372}{0.0287} & \edscore{0.5833}{0.0786} & \edscore{0.5216}{0.0974} \\
EHRMamba & \edscore{\underline{0.7606}}{0.0161} & \edscore{\underline{0.5948}}{0.0295} & \edscore{0.6306}{0.0762} & \edscore{0.5713}{0.0987} \\
OpenAI embedding 3 & \edscore{0.6721}{0.0200} & \edscore{0.5153}{0.0294} & \edscore{0.5347}{0.0802} & \edscore{0.4909}{0.0915} \\
\methodname & \edscore{\mathbf{0.8244}}{0.0142} & \edscore{\mathbf{0.6810}}{0.0290} & \edscore{\mathbf{0.7833}}{0.0685} & \edscore{\mathbf{0.8183}}{0.0653} \\
\bottomrule
\end{tabularx}
\end{edpanel}

\begin{edpanel}
\edheading{tab:ed-stay-regression-internal}{Length of stay prediction (Internal)}
\begin{tabularx}{\linewidth}{@{}M*{2}{E}@{}}
  \toprule
  \textbf{Model} & \textbf{MAE} (days) & \textbf{$R^2$} \\
  \midrule
  Age + Sex & \edscore{3.6407}{0.3082} & \edscore{-0.0253}{0.0771} \\
  CLMBR-T & \edscore{3.7652}{0.2925} & \edscore{0.0280}{0.2043} \\
  MOTOR-T & \edscore{3.7333}{0.2930} & \edscore{0.0451}{0.1768} \\
  GatorTron & \edscore{3.3945}{0.2927} & \edscore{0.0946}{0.1262} \\
  BCModernBERT & \edscore{3.3931}{0.3130} & \edscore{0.0402}{0.1501} \\
  PubMedBERT & \edscore{3.3083}{0.3017} & \edscore{0.0926}{0.0873} \\
  EHRMamba & \edscore{3.2876}{0.2795} & \edscore{\underline{0.1603}}{0.0981} \\
  OpenAI embedding 3 & \edscore{\underline{3.1689}}{0.3165} & \edscore{0.0838}{0.1291} \\
  \methodname & \edscore{\mathbf{2.6638}}{0.2723} & \edscore{\mathbf{0.3333}}{0.1300} \\
\bottomrule
\end{tabularx}
\end{edpanel}

\begin{edpanel}
\edheading{tab:ed-readmission}{30-day readmission prediction}
\edcompact
\begin{tabularx}{\linewidth}{@{}>{\raggedright\arraybackslash}p{25mm}*{4}{E}@{}}
\toprule
  & \multicolumn{2}{c}{\textbf{Internal}} & \multicolumn{2}{c}{\textbf{External}} \\
  \cmidrule(lr){2-3} \cmidrule(lr){4-5}
\textbf{Model} & \textbf{AUROC} & \textbf{AUPRC} & \textbf{AUROC} & \textbf{AUPRC} \\
\midrule
Age + Sex & \edscore{0.6585}{0.0201} & \edscore{0.3050}{0.0254} & \edscore{0.5789}{0.0563} & \edscore{0.2283}{0.0578} \\
CLMBR-T & \edscore{0.7197}{0.0184} & \edscore{0.3751}{0.0303} & \edscore{0.5361}{0.0649} & \edscore{0.2147}{0.0557} \\
MOTOR-T & \edscore{0.7198}{0.0188} & \edscore{\underline{0.4300}}{0.0322} & \edscore{0.5365}{0.0681} & \edscore{0.2564}{0.0749} \\
GatorTron & \edscore{0.6882}{0.0185} & \edscore{0.2965}{0.0224} & \edscore{0.4861}{0.0633} & \edscore{0.2050}{0.0592} \\
BCModernBERT & \edscore{0.7337}{0.0177} & \edscore{0.4051}{0.0318} & \edscore{\underline{0.6482}}{0.0583} & \edscore{0.3138}{0.0772} \\
PubMedBERT & \edscore{0.7087}{0.0179} & \edscore{0.3248}{0.0256} & \edscore{0.6097}{0.0595} & \edscore{0.2754}{0.0700} \\
EHRMamba & \edscore{\underline{0.7479}}{0.0178} & \edscore{\mathbf{0.4572}}{0.0326} & \edscore{0.5206}{0.0595} & \edscore{0.2144}{0.0608} \\
OpenAI embedding 3 & \edscore{0.7338}{0.0176} & \edscore{0.3961}{0.0310} & \edscore{0.6356}{0.0626} & \edscore{\underline{0.3562}}{0.0853} \\
\methodname & \edscore{\mathbf{0.7490}}{0.0174} & \edscore{0.3848}{0.0297} & \edscore{\mathbf{0.6969}}{0.0594} & \edscore{\mathbf{0.3842}}{0.0926} \\
\bottomrule
\end{tabularx}
\end{edpanel}

\begin{edpanel}
\edheading{tab:ed-disease-tte-internal}{Post-discharge event prediction (Internal) ($C$-index)}
\begin{tabularx}{\linewidth}{@{}M*{6}{E}@{}}
  \toprule
  \textbf{Model} & \multicolumn{1}{c}{\textbf{Overall}} & \multicolumn{1}{c}{\shortstack{\textbf{Acute kidney}\\\textbf{injury}}} & \multicolumn{1}{c}{\shortstack{\textbf{Acute}\\\textbf{myocardial}\\\textbf{infarction}}} & \multicolumn{1}{c}{\shortstack{\textbf{Acute}\\\textbf{respiratory}\\\textbf{failure}}} & \multicolumn{1}{c}{\shortstack{\textbf{Acute stroke}}} & \multicolumn{1}{c}{\shortstack{\textbf{Cardiac}\\\textbf{arrest}}} \\
  \midrule
  Age + Sex & \edscore{0.5949}{0.0062} & \edscore{0.5818}{0.0175} & \edscore{0.6812}{0.0198} & \edscore{0.5961}{0.0157} & \edscore{0.6206}{0.0152} & \edscore{0.6428}{0.0218} \\
  CLMBR-T & \edscore{0.6655}{0.0062} & \edscore{0.6844}{0.0170} & \edscore{0.7172}{0.0205} & \edscore{0.6624}{0.0179} & \edscore{0.6566}{0.0169} & \edscore{0.6599}{0.0264} \\
  MOTOR-T & \edscore{0.7042}{0.0058} & \edscore{0.7207}{0.0152} & \edscore{0.7497}{0.0187} & \edscore{0.7242}{0.0153} & \edscore{0.6777}{0.0151} & \edscore{\underline{0.7149}}{0.0225} \\
  GatorTron & \edscore{0.6799}{0.0057} & \edscore{0.7227}{0.0153} & \edscore{0.7106}{0.0197} & \edscore{0.6405}{0.0147} & \edscore{0.6819}{0.0154} & \edscore{0.6862}{0.0228} \\
  BCModernBERT & \edscore{0.7014}{0.0058} & \edscore{0.7108}{0.0162} & \edscore{0.7333}{0.0198} & \edscore{0.7063}{0.0154} & \edscore{0.6717}{0.0149} & \edscore{0.6787}{0.0231} \\
  PubMedBERT & \edscore{0.6954}{0.0057} & \edscore{0.7157}{0.0166} & \edscore{0.7096}{0.0207} & \edscore{0.7116}{0.0150} & \edscore{0.6814}{0.0161} & \edscore{0.6881}{0.0232} \\
  EHRMamba & \edscore{0.7146}{0.0058} & \edscore{\underline{0.7553}}{0.0155} & \edscore{0.7443}{0.0194} & \edscore{0.7336}{0.0148} & \edscore{\underline{0.7055}}{0.0152} & \edscore{0.6686}{0.0232} \\
\bottomrule
\end{tabularx}
\end{edpanel}

\begin{edpanel}
\edcontinued{Post-discharge event prediction (Internal) ($C$-index)}
\begin{tabularx}{\linewidth}{@{}M*{5}{E}@{}}
  \toprule
  \textbf{Model} & \multicolumn{1}{c}{\shortstack{\textbf{Deep vein}\\\textbf{thrombosis}}} & \multicolumn{1}{c}{\shortstack{\textbf{Gastrointestinal}\\\textbf{bleeding}}} & \multicolumn{1}{c}{\shortstack{\textbf{Pneumonia}}} & \multicolumn{1}{c}{\shortstack{\textbf{Pulmonary}\\\textbf{embolism}}} & \multicolumn{1}{c}{\shortstack{\textbf{Sepsis}}} \\
  \midrule
  Age + Sex & \edscore{0.5892}{0.0237} & \edscore{0.5528}{0.0158} & \edscore{0.5647}{0.0165} & \edscore{0.5379}{0.0237} & \edscore{0.5822}{0.0167} \\
  CLMBR-T & \edscore{0.6714}{0.0220} & \edscore{0.5902}{0.0167} & \edscore{0.6165}{0.0176} & \edscore{0.6679}{0.0211} & \edscore{0.7286}{0.0153} \\
  MOTOR-T & \edscore{0.7014}{0.0214} & \edscore{0.6520}{0.0162} & \edscore{0.6492}{0.0175} & \edscore{0.7128}{0.0210} & \edscore{0.7393}{0.0149} \\
  GatorTron & \edscore{0.6930}{0.0215} & \edscore{0.6388}{0.0164} & \edscore{0.6745}{0.0157} & \edscore{0.6328}{0.0220} & \edscore{0.7182}{0.0146} \\
  BCModernBERT & \edscore{0.6923}{0.0226} & \edscore{0.6908}{0.0146} & \edscore{0.7069}{0.0154} & \edscore{0.6606}{0.0211} & \edscore{0.7627}{0.0148} \\
  PubMedBERT & \edscore{0.6813}{0.0219} & \edscore{0.6799}{0.0145} & \edscore{0.6711}{0.0145} & \edscore{0.6837}{0.0206} & \edscore{0.7314}{0.0153} \\
  EHRMamba & \edscore{0.6628}{0.0235} & \edscore{0.7023}{0.0150} & \edscore{0.7041}{0.0150} & \edscore{0.7056}{0.0204} & \edscore{0.7641}{0.0152} \\
  OpenAI embedding 3 & \edscore{\underline{0.7098}}{0.0210} & \edscore{\underline{0.7132}}{0.0148} & \edscore{\underline{0.7188}}{0.0149} & \edscore{\mathbf{0.7673}}{0.0178} & \edscore{\underline{0.7889}}{0.0135} \\
  \methodname & \edscore{\mathbf{0.7346}}{0.0201} & \edscore{\mathbf{0.7590}}{0.0137} & \edscore{\mathbf{0.7449}}{0.0145} & \edscore{\underline{0.7545}}{0.0183} & \edscore{\mathbf{0.8078}}{0.0124} \\
\bottomrule
\end{tabularx}
\end{edpanel}

\begin{edpanel}
\edheading{tab:ed-disease-tte-external}{Post-discharge event prediction (External) ($C$-index)}
\begin{tabularx}{\linewidth}{@{}M*{6}{E}@{}}
  \toprule
  \textbf{Model} & \multicolumn{1}{c}{\textbf{Overall}} & \multicolumn{1}{c}{\shortstack{\textbf{Acute kidney}\\\textbf{injury}}} & \multicolumn{1}{c}{\shortstack{\textbf{Acute}\\\textbf{myocardial}\\\textbf{infarction}}} & \multicolumn{1}{c}{\shortstack{\textbf{Acute}\\\textbf{respiratory}\\\textbf{failure}}} & \multicolumn{1}{c}{\shortstack{\textbf{Acute stroke}}} & \multicolumn{1}{c}{\shortstack{\textbf{Cardiac}\\\textbf{arrest}}} \\
  \midrule
  Age + Sex & \edscore{0.6457}{0.0211} & \edscore{0.5326}{0.0636} & \edscore{0.7065}{0.0550} & \edscore{0.6072}{0.0463} & \edscore{0.6138}{0.0528} & \edscore{0.6233}{0.1308} \\
  CLMBR-T & \edscore{0.5996}{0.0231} & \edscore{0.5120}{0.0686} & \edscore{0.6884}{0.0669} & \edscore{0.5958}{0.0467} & \edscore{0.5524}{0.0605} & \edscore{0.6986}{0.1092} \\
  MOTOR-T & \edscore{0.6547}{0.0264} & \edscore{0.5146}{0.0568} & \edscore{\underline{0.7383}}{0.0706} & \edscore{0.6870}{0.0442} & \edscore{0.6159}{0.0536} & \edscore{0.6575}{0.1227} \\
  GatorTron & \edscore{0.6367}{0.0223} & \edscore{0.5386}{0.0752} & \edscore{0.7126}{0.0632} & \edscore{0.6648}{0.0485} & \edscore{0.5619}{0.0609} & \edscore{0.7671}{0.1023} \\
  BCModernBERT & \edscore{0.6628}{0.0242} & \edscore{\underline{0.6705}}{0.0635} & \edscore{0.7095}{0.0626} & \edscore{0.6447}{0.0453} & \edscore{0.4979}{0.0630} & \edscore{\mathbf{0.8356}}{0.1257} \\
  PubMedBERT & \edscore{0.6197}{0.0276} & \edscore{0.5396}{0.0749} & \edscore{0.6505}{0.0760} & \edscore{0.6413}{0.0502} & \edscore{0.5173}{0.0602} & \edscore{\underline{0.7808}}{0.0974} \\
  EHRMamba & \edscore{0.6823}{0.0249} & \edscore{0.6559}{0.0502} & \edscore{\mathbf{0.7837}}{0.0557} & \edscore{\underline{0.7115}}{0.0444} & \edscore{0.6159}{0.0538} & \edscore{0.6849}{0.1820} \\
\bottomrule
\end{tabularx}
\end{edpanel}

\begin{edpanel}
\edcontinued{Post-discharge event prediction (External) ($C$-index)}
\begin{tabularx}{\linewidth}{@{}M*{5}{E}@{}}
  \toprule
  \textbf{Model} & \multicolumn{1}{c}{\shortstack{\textbf{Deep vein}\\\textbf{thrombosis}}} & \multicolumn{1}{c}{\shortstack{\textbf{Gastrointestinal}\\\textbf{bleeding}}} & \multicolumn{1}{c}{\shortstack{\textbf{Pneumonia}}} & \multicolumn{1}{c}{\shortstack{\textbf{Pulmonary}\\\textbf{embolism}}} & \multicolumn{1}{c}{\shortstack{\textbf{Sepsis}}} \\
  \midrule
  Age + Sex & \edscore{\mathbf{0.8456}}{0.0754} & \edscore{0.6330}{0.0557} & \edscore{0.7229}{0.0517} & \edscore{0.6130}{0.1134} & \edscore{0.5594}{0.0473} \\
  CLMBR-T & \edscore{0.5368}{0.1321} & \edscore{0.5268}{0.0613} & \edscore{0.5794}{0.0631} & \edscore{0.7304}{0.1026} & \edscore{0.5756}{0.0509} \\
  MOTOR-T & \edscore{\underline{0.7279}}{0.1336} & \edscore{0.7145}{0.0523} & \edscore{0.7275}{0.0545} & \edscore{0.5913}{0.1534} & \edscore{0.5728}{0.0525} \\
  GatorTron & \edscore{0.5221}{0.1431} & \edscore{0.6286}{0.0585} & \edscore{0.5942}{0.0647} & \edscore{\mathbf{0.8609}}{0.0703} & \edscore{0.5168}{0.0489} \\
  BCModernBERT & \edscore{0.6765}{0.0946} & \edscore{0.6639}{0.0592} & \edscore{0.6399}{0.0586} & \edscore{0.6696}{0.1397} & \edscore{0.6198}{0.0479} \\
  PubMedBERT & \edscore{0.5956}{0.1569} & \edscore{0.6251}{0.0652} & \edscore{0.6190}{0.0669} & \edscore{0.6609}{0.1618} & \edscore{0.5674}{0.0469} \\
  EHRMamba & \edscore{0.6397}{0.1106} & \edscore{\mathbf{0.7549}}{0.0532} & \edscore{0.7240}{0.0543} & \edscore{0.6696}{0.0974} & \edscore{0.5834}{0.0459} \\
  OpenAI embedding 3 & \edscore{0.7059}{0.1236} & \edscore{0.7186}{0.0510} & \edscore{\underline{0.7378}}{0.0520} & \edscore{\underline{0.7478}}{0.1556} & \edscore{\mathbf{0.6771}}{0.0461} \\
  \methodname & \edscore{0.6838}{0.1054} & \edscore{\underline{0.7533}}{0.0495} & \edscore{\mathbf{0.8023}}{0.0469} & \edscore{0.6000}{0.1779} & \edscore{\underline{0.6643}}{0.0444} \\
\bottomrule
\end{tabularx}
\end{edpanel}

\begin{edpanel}
\edheading{tab:ed-retrieval-internal}{Care-pathway retrieval (Internal)}
\begin{tabularx}{\linewidth}{@{}M*{6}{E}@{}}
  \toprule
  & \multicolumn{2}{c}{\textbf{Overall}} & \multicolumn{2}{c}{\shortstack{\textbf{Coronary heart disease}}} & \multicolumn{2}{c}{\shortstack{\textbf{Hypertension}}} \\
  \cmidrule(lr){2-3} \cmidrule(lr){4-5} \cmidrule(lr){6-7}
  \textbf{Model} & \textbf{Hit@10} & \textbf{nDCG@20} & \textbf{Hit@10} & \textbf{nDCG@20} & \textbf{Hit@10} & \textbf{nDCG@20} \\
  \midrule
  CLMBR-T & \edscore{0.5892}{0.0079} & \edscore{0.1617}{0.0024} & \edscore{0.4841}{0.0227} & \edscore{0.0919}{0.0054} & \edscore{0.4968}{0.0149} & \edscore{0.0735}{0.0025} \\
  MOTOR-T & \edscore{0.7408}{0.0072} & \edscore{0.2616}{0.0031} & \edscore{0.7548}{0.0199} & \edscore{0.2084}{0.0091} & \edscore{0.5441}{0.0149} & \edscore{0.0867}{0.0026} \\
  GatorTron & \edscore{0.6135}{0.0075} & \edscore{0.1658}{0.0024} & \edscore{0.6892}{0.0212} & \edscore{0.1701}{0.0081} & \edscore{0.5713}{0.0150} & \edscore{0.0927}{0.0028} \\
  BCModernBERT & \edscore{0.7102}{0.0077} & \edscore{0.2352}{0.0029} & \edscore{0.7167}{0.0208} & \edscore{0.1748}{0.0073} & \edscore{0.5967}{0.0148} & \edscore{0.1006}{0.0029} \\
  PubMedBERT & \edscore{0.6787}{0.0074} & \edscore{0.1992}{0.0026} & \edscore{0.7146}{0.0207} & \edscore{0.1730}{0.0074} & \edscore{0.5441}{0.0151} & \edscore{0.0854}{0.0026} \\
  EHRMamba & \edscore{0.7818}{0.0075} & \edscore{0.3067}{0.0038} & \edscore{0.8436}{0.0168} & \edscore{0.2677}{0.0095} & \edscore{0.6276}{0.0144} & \edscore{0.1246}{0.0034} \\
\bottomrule
\end{tabularx}
\end{edpanel}

\begin{edpanel}
\edcontinued{Care-pathway retrieval (Internal)}
\begin{tabularx}{\linewidth}{@{}M*{6}{E}@{}}
  \toprule
  & \multicolumn{2}{c}{\shortstack{\textbf{Type 2 diabetes}}} & \multicolumn{2}{c}{\shortstack{\textbf{Cerebral infarction}}} & \multicolumn{2}{c}{\shortstack{\textbf{Lumbar disc herniation}}} \\
  \cmidrule(lr){2-3} \cmidrule(lr){4-5} \cmidrule(lr){6-7}
  \textbf{Model} & \textbf{Hit@10} & \textbf{nDCG@20} & \textbf{Hit@10} & \textbf{nDCG@20} & \textbf{Hit@10} & \textbf{nDCG@20} \\
  \midrule
  CLMBR-T & \edscore{0.4378}{0.0241} & \edscore{0.0994}{0.0065} & \edscore{0.3284}{0.0285} & \edscore{0.0455}{0.0039} & \edscore{0.6605}{0.0227} & \edscore{0.1892}{0.0096} \\
  MOTOR-T & \edscore{\underline{0.6579}}{0.0231} & \edscore{0.1298}{0.0059} & \edscore{0.5867}{0.0299} & \edscore{0.0904}{0.0054} & \edscore{0.7945}{0.0194} & \edscore{0.3328}{0.0118} \\
  GatorTron & \edscore{0.3828}{0.0236} & \edscore{0.0786}{0.0055} & \edscore{0.7897}{0.0250} & \edscore{0.2514}{0.0135} & \edscore{0.8845}{0.0152} & \edscore{0.3487}{0.0105} \\
  BCModernBERT & \edscore{0.5191}{0.0247} & \edscore{0.0985}{0.0055} & \edscore{0.8118}{0.0237} & \edscore{0.2227}{0.0114} & \edscore{0.9376}{0.0117} & \edscore{0.4905}{0.0121} \\
  PubMedBERT & \edscore{0.4833}{0.0244} & \edscore{0.0898}{0.0054} & \edscore{0.7712}{0.0253} & \edscore{0.2113}{0.0119} & \edscore{0.9145}{0.0134} & \edscore{0.4055}{0.0107} \\
  EHRMamba & \edscore{0.6531}{0.0233} & \edscore{\underline{0.1974}}{0.0096} & \edscore{0.6531}{0.0286} & \edscore{0.1344}{0.0084} & \edscore{0.8891}{0.0151} & \edscore{0.4071}{0.0120} \\
\bottomrule
\end{tabularx}
\end{edpanel}

\begin{edpanel}
\edcontinued{Care-pathway retrieval (Internal)}
\begin{tabularx}{\linewidth}{@{}M*{6}{E}@{}}
  \toprule
  & \multicolumn{2}{c}{\shortstack{\textbf{Lumbar spinal stenosis}}} & \multicolumn{2}{c}{\shortstack{\textbf{Osteoporosis}}} & \multicolumn{2}{c}{\shortstack{\textbf{Renal cyst}}} \\
  \cmidrule(lr){2-3} \cmidrule(lr){4-5} \cmidrule(lr){6-7}
  \textbf{Model} & \textbf{Hit@10} & \textbf{nDCG@20} & \textbf{Hit@10} & \textbf{nDCG@20} & \textbf{Hit@10} & \textbf{nDCG@20} \\
  \midrule
  CLMBR-T & \edscore{0.7354}{0.0200} & \edscore{0.2105}{0.0086} & \edscore{0.6858}{0.0217} & \edscore{0.2452}{0.0115} & \edscore{0.6855}{0.0217} & \edscore{0.2031}{0.0098} \\
  MOTOR-T & \edscore{0.8479}{0.0164} & \edscore{0.3727}{0.0130} & \edscore{\mathbf{0.9226}}{0.0126} & \edscore{0.5891}{0.0137} & \edscore{0.8655}{0.0158} & \edscore{0.4197}{0.0146} \\
  GatorTron & \edscore{0.8854}{0.0146} & \edscore{0.3353}{0.0094} & \edscore{0.7677}{0.0199} & \edscore{0.2684}{0.0106} & \edscore{0.6573}{0.0223} & \edscore{0.1419}{0.0065} \\
  BCModernBERT & \edscore{0.9208}{0.0122} & \edscore{0.4049}{0.0103} & \edscore{0.8142}{0.0183} & \edscore{0.3472}{0.0128} & \edscore{0.8373}{0.0173} & \edscore{0.2983}{0.0103} \\
  PubMedBERT & \edscore{0.9229}{0.0121} & \edscore{0.3284}{0.0087} & \edscore{0.8009}{0.0187} & \edscore{0.2539}{0.0091} & \edscore{0.7722}{0.0196} & \edscore{0.2130}{0.0091} \\
  EHRMamba & \edscore{0.9187}{0.0123} & \edscore{0.4010}{0.0103} & \edscore{0.8960}{0.0145} & \edscore{0.5064}{0.0150} & \edscore{0.9024}{0.0137} & \edscore{0.3707}{0.0103} \\
\bottomrule
\end{tabularx}%
\end{edpanel}

\raggedbottom
\clearpage
\subsection*{Ablation studies}

\begin{edpanel}
\edheading{tab:ed-rollout-steps}{Downstream performance by inference rollout depth}
%
\par\smallskip
\end{edpanel}

\begin{edpanel}[1.5]
\edheading{tab:ed-training-paradigm}{Clinical performance by training paradigm}
%
\end{edpanel}

\begin{edpanel}[1.5]
\edheading{tab:ed-pretraining-data-scaling}{Downstream performance by pretraining corpus size and composition}
\setlength{\tabcolsep}{2pt}
%
\par\smallskip
\end{edpanel}

\clearpage

\begingroup
\definecolor{caseink}{HTML}{263B48}
\definecolor{casetag}{HTML}{3D6871}
\definecolor{casefield}{HTML}{315E78}
\noindent\hypertarget{box:event-encoding}{}%
{\small\bfseries Extended Data Box 1\enspace\textbar\enspace Synthetic inpatient record with community-acquired pneumonia\par}
\begin{lstlisting}[
  basicstyle=\ttfamily\fontsize{7.5}{8.8}\selectfont\color{caseink},
  columns=fullflexible, keepspaces=true, showstringspaces=false, upquote=true,
  alsoletter={_}, emph={sex,age,admission_department,discharge_department},
  emphstyle=\color{casefield}, moredelim={[s][\bfseries\color{casetag}]{<}{>}},
  backgroundcolor=\color{casefield!4}, rulecolor=\color{casefield!25},
  frame=single, framerule=0.35pt, framesep=5pt, xleftmargin=6pt, xrightmargin=6pt,
  aboveskip=5pt, belowskip=5pt
]
<CONTEXT>
  source_table: Patient details
  sex: female
  source_table: Stay details
  age: 58
  admission_department: Respiratory Medicine
  source_table: Admission note
  chief_complaint: Fever and productive cough for 3 days, starting at home.
  illness_history: Type 2 diabetes, [...]
  personal_history: Former smoker.
  menstrual_history: Reached menopause at age 51.
  family_history: [...]
  [...]
</CONTEXT>
<ASSESSMENT time="0h">
  source_table: Admission note
  admission_diagnosis: Suspected pneumonia <diag_255848>
</ASSESSMENT>
<OBSERVATION time="0h">
  source_table: Imaging reports
  name: Portable chest X-ray (CXR), AP view
  finding: Right lower lobe consolidation and a moderate right pleural effusion.
  conclusion: Findings consistent with right lower lobe pneumonia and pleural effusion.
</OBSERVATION>
<INTERVENTION time="0h">
  source_table: Medication orders
  order_name: Levofloxacin <drug_1742253>
  amount: 750
  unit: mg
  method: Intravenous infusion over 90 min
</INTERVENTION>
<INTERVENTION time="6h">
  source_table: Procedure records
  operation_name: Diagnostic thoracentesis <op_4070693>
  operation_steps: Right pleural fluid sampled under ultrasound guidance.
  anesthesia_type: Local
</INTERVENTION>
<OBSERVATION time="9h">
  source_table: Progress notes
  text: Cough persists. Breathing is more comfortable at rest.
</OBSERVATION>
<OBSERVATION time="24h">
  source_table: Laboratory results
  name: Complete blood count with differential
  specimen_name: EDTA whole blood
  details: [{name: WBC count <lab_3010813>; result: 14.2; unit: 10^9/L; ref_interval: 3.5-9.5}, ...]
</OBSERVATION>
[...]
<ASSESSMENT time="72h">
  source_table: Stay details
  discharge_department: Respiratory Medicine
  source_table: Discharge summary
  discharge_diagnosis: Community-acquired pneumonia <diag_4293463>
  discharge_outcome: Stable
  [...]
</ASSESSMENT>
\end{lstlisting}
\endgroup

\end{document}